\documentclass[final,twocolumn]{elsarticle}

\usepackage{amsmath,amssymb,amsfonts}
\usepackage{graphicx}
\usepackage{subfig}
\usepackage{url}
\usepackage{booktabs}
\usepackage{multirow}
\usepackage{array}
\usepackage{algorithm}
\usepackage{algorithm}
\usepackage{algpseudocode}
\usepackage{subfig}
\usepackage{hyperref}
\usepackage{float}
\usepackage{xcolor}
\usepackage{hyperref}

\hypersetup{colorlinks=true, linkcolor=blue, citecolor=blue, urlcolor=blue}
\journal{Engineering Applications of Artificial Intelligence}

\begin{document}

\begin{frontmatter}

\title{Short-term multi-region electricity demand forecasting using multitasking weight-tied recursive networks with deep ensembling}

\author[1]{Ammar Kamoona} 
\author[2]{Hui Song}%
\author[1]{Mahdi Jalili} 
\author[3]{Peter McTaggart}
\author[1]{Xinghuo Yu}
\affiliation[1]{organization={School of Engineering, RMIT University},
            city={Melbourne},
            postcode={3000}, 
            state={VIC},
            country={Australia}}

\affiliation[2]{organization={School of Computer and Information Sciences, University of Newcastle},
            city={Callaghan},
            postcode={2308}, 
            state={NSW},
            country={Australia}}
            
\affiliation[3]{organization={Powercor/Citypower},
            city={Melbourne},
            postcode={3000}, 
            state={VIC},
            country={Australia}}

\begin{abstract}
Short-term electricity load demand forecasting across multiple interconnected regions is challenging and important for effective scheduling and demand management in smart grids. Yet, it is often carried out independently for each region and ignores the shared patterns that can be useful for more accurate forecasting. Using a shared architecture raises a new problem represented by negative transfer. Existing multitask approaches address this with mixture-of-experts routing, which adds parameters and architectural complexity. This paper introduces the Recursive Multitask Network (Rec.MTR) for multi-region, multi-horizon electricity demand forecasting that is parameterised by the ensemble size $N$. The proposed architecture replaces expert routing with weight-tied recursive blocks (looped transformer), allowing them to capture shared patterns across regions while improving forecasting performance. Rec.MTR uses a shared two-layer LSTM encoder with a weight-tied recursion block that uses gated residual updates. Each region receives its own feature-wise linear modulation conditioning and a dedicated prediction head. At $N = 1$, a single model (approximately 17,500 parameters) reduces the average test error of per-region baselines by 52\% on five Australian NEM regions over three months of half-hourly data. At $N = 5$, five independently trained copies are averaged (DE-Rec.MTR), achieving the lowest error at all four forecast horizons and in sixteen of twenty region-horizon settings. A per-region transfer analysis confirms strictly positive transfer in all twenty region-horizon cells, while standard multitask backbones show negative transfer in four cells. The full ensemble totals about 87,500 parameters, comparable to five single-region models, yet delivers both higher accuracy and calibrated uncertainty estimates.
\end{abstract}



\begin{keyword}
electricity demand forecasting \sep deep ensemble \sep multitask learning \sep recursive neural networks \sep parameter sharing \sep feature-wise linear modulation

\end{keyword}

\end{frontmatter}


\section{Introduction}
\subsection{Background and motivation}
Electricity grids worldwide are experiencing increasing penetration of variable renewable energy sources, distributed
battery storage, and flexible loads.  As the generation mix shifts towards the variable renewable sources, sustaining the
balance between electricity supply and demand becomes increasingly dependent on more accurate forecasting and flexible framework operation, so advancements in forecasting accuracy can help decrease operational costs and sharpen system
reliability~\cite{abbas2026multi}. Short-term demand forecasts at half-hourly resolution support several critical operational decisions, including unit commitment, economic dispatch, reserve sizing, and market bidding. For example, in the Australian National Electricity Market (NEM), generation is dispatched every five minutes across the
five interconnected regions.  Hence, accurate regional demand forecasts are a prerequisite for the transition to a net-zero
grid~\cite{aemo2024isp}.  Since the five NEM regions share widespread dynamics (daily and weekly periodicity, temperature sensitivity) yet differ in absolute demand levels and industrial mix, an approach that can use this cross-region arrangement while preserving region-specific adaptation is attractive.

The need for multi-region demand forecasting extends well beyond Australia. China's State Grid spans provincial regions with distinct load and climate profiles~\cite{guo2017multi}. The ENTSO-E system coordinates demand across European national control areas~\cite{entsoe2019demandforecast}, and North American system operators such as PJM and CAISO forecast load across many interconnected zones~\cite{pjm2025loadforecasting}. In all these settings, neighbouring regions share strong temporal and weather-driven patterns yet differ in demand level and industrial composition. This common structure motivates forecasting approaches that can exploit cross-region dependencies while retaining region-specific adaptation.

Forecasting performance remains dependent on factors such as the attributes of the demand data, forecasting horizon, and
application context.  Counting on an individual predictor may limit the robustness of forecasting performance, specifically
when demand patterns differ across regions or operating conditions.  These shortcomings motivate the examination of
frameworks that can employ extra predictive capabilities while boosting the consistency of forecasting performance across varied regional demand profiles.

Deep learning has become the primary strategy for short-term load forecasting; several recent reviews provided a broad
overview of its methodological development and applications~\cite{eren2023review}.  Recurrent architectures, such as long
short-term memory (LSTM) networks are extensively employed as they can capture the daily and weekly periodicity of electricity
demand~\cite{kong2019lstm,shi2018deep}.  Shi et al.~\cite{shi2018deep} put forward a pooling deep RNN that shares lower layers across households and specializes upper layers, an early form of parameter sharing for load forecasting.  Convolutional-recurrent hybrids~\cite{lai2018lstnet} and more recently segment-wise RNNs such as SegRNN~\cite{lin2025segrnn} have further improved accuracy on long sequences.  Transformer-based architectures including the Informer and deep state-space
models~\cite{rangapuram2018deep} have extended point forecasts to full predictive distributions~\cite{zhou2021informer}, PatchTST~\cite{nie2023patchtst}, and TimesNet~\cite{wu2023timesnet} have been recently applied to energy time
series, and probabilistic methods such as DeepAR~\cite{salinas2020deepar}. Haben et al.~\cite{haben2024review} provide a comprehensive review of this progress.  Despite these advances, no single deep learning architecture consistently outperforms others across all load forecasting applications.

We propose two configurations to solve the problem of multi-region short term load forecasting, both relying on weight-tied
recursion blocks. The first is the Recursive Multitask Network (Rec.MTR), $N=1$.  We substitute the expert routing with per-region feature-wise linear modulation (FiLM) conditioning~\cite{perez2018film} and per-region prediction heads, enabling the same block to function differently for each region using only a few hundred parameters per region.  The second configuration is the Deep Ensemble of Recursive Multitask Networks (DE-Rec.MTR). It trains $N = 5$ versions of the Rec.MTR model from different random initialization seeds, then averages predictions at test time.  As each model is small (around 17,500 parameters), the deep ensemble method~\cite{lakshminarayanan2017ensembles} improves accuracy and uncertainty
estimation without additional computation. Sections~\ref{sec:relt_works} and ~\ref{sec:contri} review the relevant literature, identify the research gaps, and introduce our contributions.

\subsection{Related work and research gaps}
\label{sec:relt_works}
We organised the literature into four subsections: ensemble methods and uncertainty quantification, multitask learning, multi-region forecasting with mixture-of-experts routing, and recursive architectures with feature-wise conditioning.

\textbf{Ensemble methods and uncertainty quantification.}
Ensemble techniques that combine multiple base models offer the implemented way to tackle this inconsistency.  Recent works
verify their broad adoption in load forecasting, from tree-based gradient boosting models to deep neural network ensembles~\cite{haben2024review}.  Among neural network approaches, Gao et al.~\cite{gao2022ensemble} advance an ensemble of deep random vector functional link networks that diversifies base learners through the random feature mapping.  Deep ensembles~\cite{lakshminarayanan2017ensembles} improve the performance by training $N$ copies of the same architecture
from distinct random initializations and averaging their predictions.  Wilson and Izmailov~\cite{wilson2020bayesian} connect this to Bayesian model averaging. Fort et al.~\cite{fort2019deep} show from a loss-landscape viewpoint
that independently trained members analyze diverse basins of attraction, which explains why their average outperforms any
single member. Mashlakov et al.~\cite{mashlakov2021assessing} find that deep ensembles
consistently outperform single models for multivariate probabilistic forecasting at much lower cost than
population-based alternatives in energy forecasting. Schulz et al.~\cite{schulz2026aggregating} uncover that how ensemble outputs are combined impacts forecast quality as much as the number of
members. Al-Gabalawy et al.~\cite{algabalawy2021uq} benchmark five uncertainty methods
on power-system data, with deep ensembles among the strongest performers.  No architectural changes are needed for deep ensembles, and they are parallel to train; indeed, they consistently rank among the best approaches for both point accuracy and uncertainty estimation~\cite{lakshminarayanan2017ensembles,fort2019deep}.
Among population-based ensemble strategies, Song et
al.~\cite{song2025msmtel} suggest MSMT-EL, the multi-swarm multi-tasking ensemble learning model, where it trains a further population of LSTMs via particle swarm optimization (PSO) and combines their forecasts with PSO-optimized weights, building on an earlier two-stage multitask framework~\cite{song2023twostage}.  However, multiple rounds of metaheuristic optimization per ensemble member are required by population-based training, making the approach expensive to scale to more regions or longer horizons. A lightweight ensemble strategy that avoids population-based optimisation while retaining multitask capability remains an open problem.

\textbf{Multitask learning.}
Multitask learning (MTL)~\cite{crawshaw2020mtl} boosts generalization by sharing representations across related tasks, multiplying the data available to each task through the shared parameters and regularizing each task through the others. Crawshaw~\cite{crawshaw2020mtl} surveys the deep MTL literature, distinguishing hard parameter sharing (a typical trunk withtask-specific heads) from soft sharing (separate networks with regularized similarity); Zhang and Yang~\cite{zhang2021survey} supply a
broader taxonomy.In energy forecasting, MTL has been applied at wide scales.
Jiang et al.~\cite{jiang2021multitask} combine multitask and multi-information
streams to borrow strength across many customers with limited per-customer data.  Zhang et al.~\cite{zhang2020entropy} use a deep belief network with a multitask regression head for joint electricity, heat, and gas load prediction.  Zhang et al.~\cite{zhang2025multitask} expand multitask forecasting to long multivariate sequences, projecting load, price and weather signals together.  Zaballa et
al.~\cite{zaballa2025adaptive} suggest an adaptive MTL for probabilistic load forecasting, extending their earlier online formulation~\cite{zaballa2024online}.  Song et al.~\cite{song2023twostage} reveal that a two-stage multitask framework can outperform autonomous per-region models, and the MSMT-EL baseline~\cite{song2025msmtel} combines MTL with ensemble learning via Particle Swarm Optimization (PSO). However, none of the aforementioned methods combine multitask learning with recursive weight-sharing or lightweight conditioning to
control per-region adaptation.

\textbf{Multi-region forecasting and mixture-of-experts.}
Given the relevance of multi-region electricity demand forecasting to the problem considered herein, several notable contributions have been made to this field.
Zhu et al.~\cite{zhu2025triforecaster} define the Multi-Region Electricity Load Forecasting (MRELF) problem and outline its primary challenges.  To address these challenges, they introduce a tri-dimensional mixture-of-experts architecture called
TriForecaster. Zhou et al.~\cite{zhou2026mgbt} propose a graph Bayesian
transformer (M-GBT) that considers inter-regional dependencies.
Zaregarizi et al.~\cite{zaregarizi2026uncertainty} provethe benefits of utilizing
shared learning for district-level demand forecasting. These studies highlight the potential benefits of sharing features across regions to exploit common temporal or
weather-related characteristics while still considering differences between those regions.  However, finding a balance between shared features and regional differences is challenging: sharing too many parameters can cause negative transfer of
information between regions with significant differences in demand characteristics, limiting performance of individual regions.

One approach to enabling task-specific specialization within a shared model is through mixture-of-experts (MoE) architectures~\cite{shazeer2017moe}.  Sievers et al.~\cite{sievers2024moe} combine MoE models with federated learning for load and photovoltaic forecasting, and Huang et al.~\cite{huang2026camoe} introduce a cycle-aware
adaptive MoE (CAMoE) model tailored for high-demand periods.  In the wider context of time-series forecasting, examples include FAME~\cite{li2026fame} and N-BEATS-MOE~\cite{matos2025nbeats}. One of the major challenges with MoE models is that a single
softmax gating mechanism can collapse onto a single expert, starving the other experts of training data~\cite{wang2026wlmoe}. Furthermore, it is still an open question whether routing mechanisms provide benefits when the model already shares a backbone across multiple tasks, an issue that we investigate directly in this work.


\textbf{Recursive networks and feature-wise conditioning.}
Recursive models reuse parameter blocks to achieve depth.  The
Universal Transformer~\cite{dehghani2019universal} proposed by Dehghani et al.\
reuses the transformer block with adaptive stopping.  For time
series tasks, SCINet~\cite{liu2022scinet} used recursive downsampling
convolution and interaction, while SegRNN~\cite{lin2025segrnn} explored
segmented recurrent networks for long-term forecasting.
RTSM~\cite{tenzing2026rtsm} uses single-state recursive weight-tying on
multivariate time series.  Stateflow~\cite{gharwi2026stateflow} explored
alternative recurrent structures for long horizon forecasting,
specifically designed to limit error accumulation during
multi-step prediction.
Mixture-of-Recursions (MoR) by Bae et al.~\cite{bae2025mor} combine
recursive weight sharing with mixture of experts, where a
routing network determines which expert block to use and how
many times.
In all these cases, complex routing or early stopping mechanisms
have been used in combination with recursive models.  None of
these methods target energy forecasting, and recursive
weight-sharing has not been combined with multitask learning.

Feature-Wise Linear Modulation (FiLM)~\cite{perez2018film} performs
channel-wise affine scaling and shifting the conditioning
information provided.  Although initially proposed for
vision-and-reasoning tasks, FiLM has found applications in
sequences (Temporal FiLM~\cite{octaviano2026film}) and graph-structured data
(GNN-FiLM~\cite{brockschmidt2019gnnfilm}).  FiLM-Ensemble~\cite{turkoglu2022filmensemble} proved that
different FiLM parameters can implicitly form an ensemble inside
one network.
However, FiLM conditioning has not been implemented within
recursive blocks for multi region load forecasting.

\begin{figure*}[t]
\centering
\includegraphics[width=\linewidth]{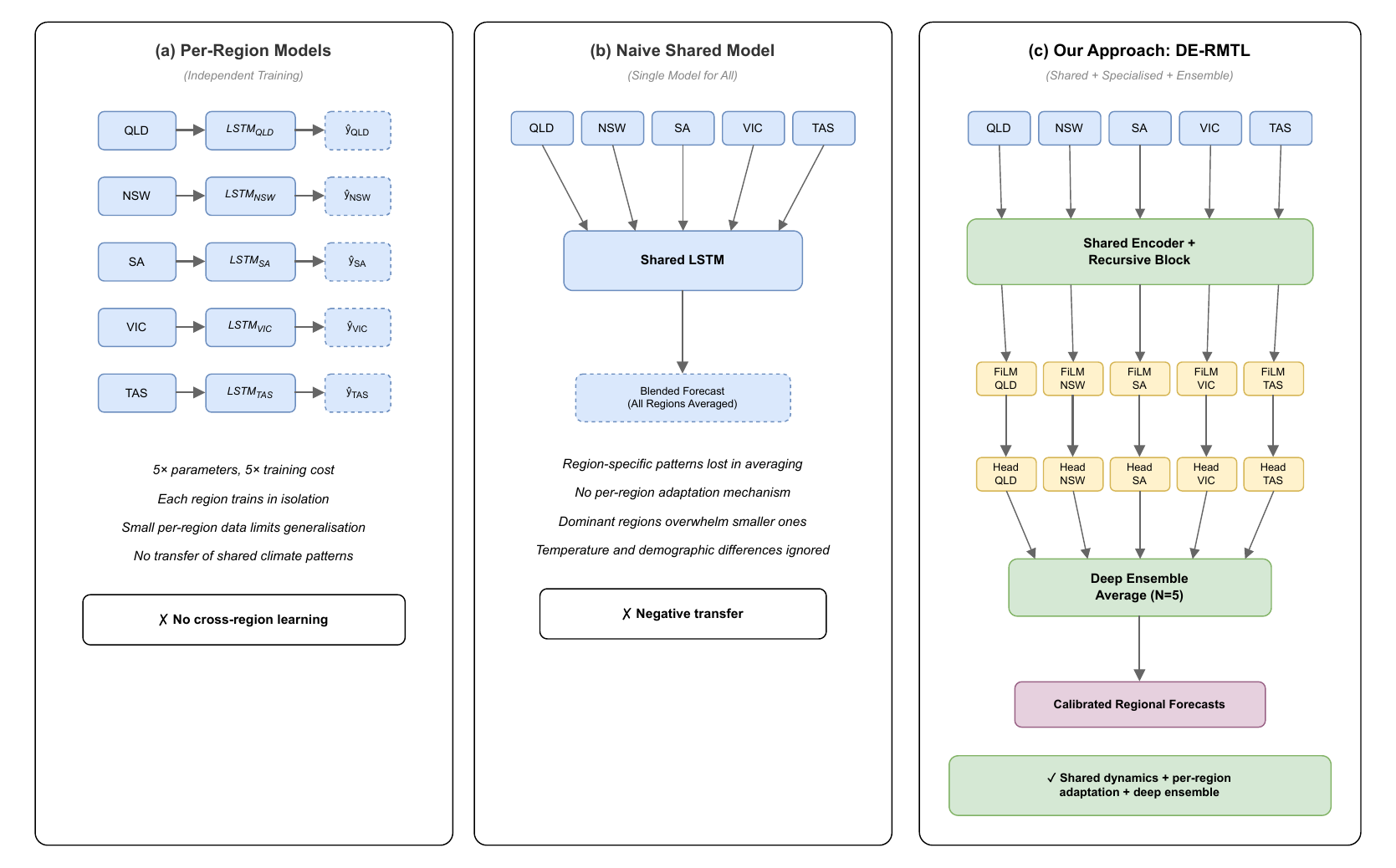}
\caption{Motivation for the proposed approach. (a) Per-region models train in isolation and cannot exploit cross-region patterns. (b) A naive shared model forces all regions through identical parameters, causing negative transfer. (c) Our approach shares the encoder and recursion dynamics across all regions while per-region FiLM conditioning and readout heads preserve region-specific adaptation, and a deep ensemble of $N=5$ members reduces forecast variance.}
\label{fig:motivation}
\end{figure*}

Figure~\ref{fig:motivation} highlights the issue.
Region-specific models learn independently and cannot take
advantage of cross-region patterns.  The naive shared model
makes all regions pass through the same set of parameters and
suffers from negative transfer as shown in Section~\ref{sec:negtrans}.
MSMT-EL~\cite{song2025msmtel} solves both issues by applying
population-based ensemble training with PSO but requires large
computation overheads.  Routing-based models like
TriForecaster~\cite{zhu2025triforecaster} and CAMoE~\cite{huang2026camoe} enable per-region
specialization but adding routing complexity, and the
gate-collapse problem highlighted in the MoE
literature~\cite{wang2026wlmoe} raises additional concerns.  Weight-tied
recursion has recently been proposed as a parameter-efficient
approach to depth~\cite{tenzing2026rtsm,gharwi2026stateflow}, and FiLM conditioning is a well-established specialization technique~\cite{perez2018film,turkoglu2022filmensemble}.
However, none of them have yet been combined into a multitask
architecture for regional demand forecasting.  Our goal is to
address this gap by designing a lightweight architecture that can
share cross-region dynamics while adapting to each region at a
low cost.  As each member is small, our design also enables
cheap deep ensembling.

\subsection{Contributions}
\label{sec:contri}

To address these gaps, in multi-region demand
forecasting, we find that the complex routing is unnecessary.
A single recursive block can be conditionally applied to each
region.  As weight-sharing results in compact models, recursive
weight-sharing is ideal for deep ensemble methods.  We follow
the same approach as FiLM~\cite{perez2018film} but place FiLM inside the
recursion block.

We propose the Recursive Multitask Network (Rec.MTR), parameterised by the ensemble size $N$. The Rec.MTR uses the
weight-tied recursion block of the MoR framework~\cite{bae2025mor} but
omit the mixture-of-experts routing, using a single block
repeated a set number of times with gated residual connections.
Depth is gained through reuse of the same block, not extra
parameters.  We substitute the expert routing with per-region
feature-wise linear modulation (FiLM) conditioning~\cite{perez2018film} and
per-region prediction heads, enabling the same block to function
differently for each region using only a few hundred parameters
per region. We also introduce the Deep Ensemble of Recursive
Multitask Networks (DE-Rec.MTR).  It trains $N = 5$ versions of
the Rec.MTR model, all from different random initialization
seeds, then averages predictions at test time.  As each model is
small (around 17,500 parameters), the deep ensemble
method~\cite{lakshminarayanan2017ensembles} improves accuracy and uncertainty estimation
without additional computation.  Figure~\ref{fig:arch_mtl} depicts the full
architecture.

The main contributions of this work are summarised as
follows:
\begin{enumerate}
    \item We propose the Recursive Multitask Network (Rec.MTR), parameterised by the ensemble size $N=1$, the core architecture that uses a weight-tied recursion block
    with per-region FiLM conditioning and per-region prediction
    heads to predict demand for five regions with one shared
    backbone.
    \item We propose a second configuration, Deep Ensemble of Recursive Multitask
    Networks (DE-Rec.MTR), an extension that trains five independent copies of the Rec.MTR model from different random seeds and averages their forecasts.

    \item We demonstrate, through systematic ablation, that
    multitask training and deep ensembling contribute
    complementary gains: multitask training provides the dominant
    improvement by exploiting cross-region signal, and deep
    ensembling adds a further 6\% reduction relative to a single
    multitask model by averaging out model-specific noise.  We
    introduce a per-region transfer metric and show that the
    proposed architectures achieve strictly positive transfer in
    all twenty region-horizon cells, while standard MTL backbones
    show negative transfer in four cells.

    \item We compare against a recent multi-swarm ensemble
    baseline~\cite{song2025msmtel}, a jointly trained mixture-of-experts
    model, and two recursive mixture-of-experts variants with
    more complex routing, and find that the simpler single-block
    multitask design with deep ensembling outperforms all of
    them, confirming that routing complexity is not needed when
    the model is already multitask and ensemble.
\end{enumerate}

The remainder of this paper is organised as follows.
Section~\ref{sec:problem} formulates the multi-region forecasting problem.
Section~\ref{sec:recursion} introduces weight-tied recursion blocks and explains
how our use differs from the existing mixture-of-experts
formulation.  Section~\ref{sec:method} presents the proposed architectures: the
Rec.MTR network with all its components and training procedure,
followed by the deep ensemble extension (DE-Rec.MTR).
Section~\ref{sec:exp} reports the data, the experimental setup, and the
results.  Section~\ref{sec:conc} concludes.

\section{Problem formulation}
\label{sec:problem}
We consider \(S\) regions, and each region $s,$ \(s\in\{1,\ldots,S\}\) has electricity demand and ambient temperature data recorded at a half-hourly interval. The common practice is to consider each region as a separate forecasting task. In this paper, we consider MTL to model temporal interactions between these regions. Thus, a single model will capture shared temporal patterns across various regions and will allow the model to learn region-specific behaviors using distinct prediction heads.

For region \(s\) and time step $t$, we have
\begin{equation}
\mathbf{x}_{s,t}
=[d_{s,t},\,T_{s,t}],
\end{equation}
where $d_{s,t}$ and $T_{s,t}$ denote electricity demand and ambient
temperature, respectively. We consider an input window of \(T_w\) consecutive half-hourly steps. Let \(X_s(t)\) be the input matrix of region \(s\) ending at time step \(t\), then it is given by
\begin{equation}
  \mathbf{X}_s(t) = \bigl[\mathbf{x}_{s,t-T_w+1},\;\dots,\;\mathbf{x}_{s,t}\bigr]
  \in \mathbb{R}^{T_w \times 2},
  \label{eq:input}
\end{equation}
The demand target that we will learn to predict for region $s$, and \(h\) steps in the future, is given by
\begin{equation}
  y_s^{(h)}(t) = d_{s,\,t+h}.
  \label{eq:target}
\end{equation}

The learning objective here is to find, for each horizon \(h\), a mapping \(F_s^{(h)}\) such that \(\hat{y}_s^{(h)}(t) = F_s^{(h)}\!\bigl(\mathbf{X}_s(t)\bigr)\) yields the smallest joint forecast error in all the \(S\) regions and for all the training instances as given in Eq.~\eqref{eq:objective}.
\begin{equation}
			\boldsymbol{\Theta}^{(h)*}
			= \arg\min_{\boldsymbol{\Theta}^{(h)}}
			\frac{1}{S}\sum_{s=1}^{S}
			\mathbb{E}\!\left[
			\bigl(y_s^{(h)}(t) - \hat{y}_s^{(h)}(t)\bigr)^{2}
			\right],
			\label{eq:objective}
		\end{equation}
Here, \(\boldsymbol{\Theta}^{(h)}\) denotes the parameter vector for horizon \(h\) that consists of both the shared and region specific components. Details on this decomposition are provided in Section~\ref{sec:method}.

We adopt a direct multi-step forecasting strategy, i.e., develop a different model for each horizon $h \in \{1,3,6,12\}$, corresponding to 0.5, 1.5, 3 and 6 hours ahead. The models predict demand at their target horizon as follows.
\begin{equation}
  \hat{y}_s^{(h)}(t) = F_s^{(h)}\!\bigl(\mathbf{X}_s(t)\bigr).
  \label{eq:direct}
\end{equation}
The iterated forecasting method addresses this issue by cascading multiple one-step models. However, this method is known to suffer from degrading accuracy at horizons beyond a few steps due to the compounding effect of one-step errors over the forecast path.

Multi-region settings create two competing demands. First, combining data across regions increases the effective size of the training set and helps the model capture dynamics like the morning and evening demand ramps and the temperature response. Second, for all regions to use the same parameters ignores variations in demand and industrial mix as well as sensitivity to different weather conditions, and negative transfer is a real possibility. Our method attempts to resolve this by keeping the majority of the model parameters the same across regions and adding a few parameters for each region that capture the remaining variations.

\subsection{Weight-tied recursion blocks}
\label{sec:recursion}

In this paper, we employ weight-tied recursion blocks. A weight-tied (recursive) network applies the same block of parameters~$f$ multiple times in the forward pass, producing a sequence of latent states $h^0, h^1, \dots, h^{N_r}$. Depth comes from the number of applications~$N_r$, not from distinct layers, so the parameter count stays constant regardless of depth. Dehghani et al.~\cite{dehghani2019universal} introduced this idea in the Universal Transformer, where a single Transformer block is applied repeatedly with an adaptive halting mechanism inspired by adaptive computation time. More recently, Bae et al.\ \cite{bae2025mor} extended weight-tied recursion into the Mixture-of-Recursions (MoR) framework. The routing logic in this design adds flexibility but also adds parameters, training complexity, and the need for auxiliary load-balancing losses.

Our work takes the core idea of weight-tied recursion from MoR but departs from the mixture-of-experts design in three ways. First, we use a single shared recursion block rather than a bank of expert blocks with a router. Second, instead of routing inputs to different experts, we condition the shared block on the region identity through feature-wise linear modulation (FiLM) \cite{perez2018film}, which adapts the block to each region at a cost of only $2d$ parameters per region rather than a full expert network. Third, we apply this recursive multitask architecture to energy time-series forecasting, where input sequences are short ($T_w = 48$) and the number of tasks (regions) is moderate ($S = 5$), so the compactness of weight tying is valuable.

\textbf{Advantages of weight-tied recursion}: Weight-tied recursion offers four practical advantages over conventional stacked architectures and over the MoR mixture-of-experts design.

\textit{Parameter efficiency.} Increasing the number of recursion steps $N_r$ increases the effective depth of the network without adding any parameters, because the same block is reused. A model with $N_r = 3$ has three times the effective depth of a model with $N_r = 1$ but exactly the same parameter count.

\textit{Implicit regularisation.} Because all recursion steps share the same weights, the block must learn a transformation that is useful when applied repeatedly, which prevents the block from overfitting to step-specific patterns. This acts as a form of implicit regularisation that is absent in conventional stacked networks where each layer has its own parameters.

\textit{Adjustable depth.} The recursion depth $N_r$ can be tuned as a hyperparameter without changing the model size, making it straightforward to search for the optimal depth per forecast horizon without redefining the architecture.

\textit{Ensemble compatibility.} The compactness of weight-tied models makes deep ensembling practical at low cost. In our setting, each ensemble member has approximately 17,500 parameters, so a five-member ensemble totals roughly 87,500 parameters, which is comparable to five separate single-task models (approximately 85,000 parameters). By contrast, ensembling a model with four expert blocks (as in the recursive MoE variant) would require storing and running roughly 30,000 parameters per member. Table~\ref{tab:complexity} in Section~\ref{sec:method} provides a detailed comparison of model sizes across all methods. Section~\ref{fig:arch_mtl} describes the full architecture.

\section{Proposed architectures}
\label{sec:method}

This section presents the two configurations we propose: the Recursive Multitask Network (Rec.MTR), our core architecture, and the Deep Ensemble of Recursive Multitask Networks (DE-Rec.MTR), a lightweight extension that averages multiple Rec.MTR copies for additional accuracy. We describe the components of Rec.MTR first (Sections~\ref{sec:encoder}--\ref{sec:train_mtl}), then introduce DE-Rec.MTR as a wrapper around it (Section~\ref{sec:derm}).

\subsection{Overview of the Rec.MTR architecture}

\begin{figure}[t]
\centering\includegraphics[width=\linewidth]{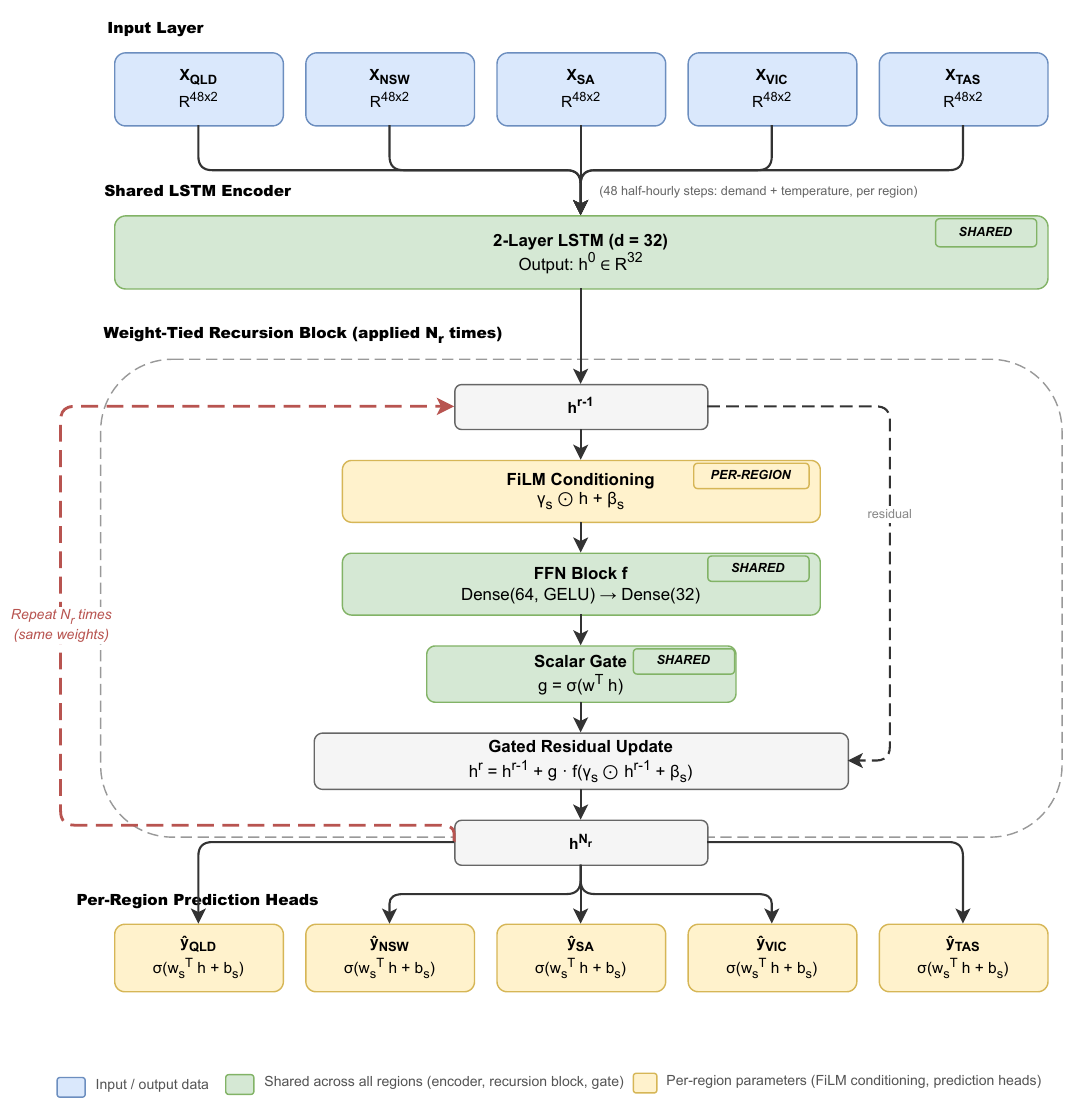}
\caption{Architecture of the Recursive Multitask Network (Rec.MTR). A shared two-layer LSTM encoder and a single weight-tied recursion block (applied $N_r$ times with the same weights) process the input windows of all five regions. Per-region FiLM parameters $(\gamma_s, \beta_s)$ condition the shared block, and a per-region prediction head produces each region's demand forecast.}
\label{fig:arch_mtl}
\end{figure}

The Recursive Multitask Network (Rec.MTR) is shown in Fig.~\ref{fig:arch_mtl}. It has four components: (i) a shared LSTM encoder that maps each region's input window to a latent state, (ii) a shared weight-tied recursion block that refines the state through gated residual updates, (iii) per-region FiLM conditioning that scales and shifts the latent state to match each region's demand profile, and (iv) per-region prediction heads that produce the scalar forecast.

The shared parameters $\theta$ (encoder, recursion block, and gate) carry the cross-region signal, while the per-region parameters $\phi_s$ absorb region-specific differences. All components are trained jointly on the pooled data of all regions, so every gradient step updates the shared parameters with evidence from the entire dataset. The following subsections describe each component, the training procedure, and the deep ensemble extension.

\subsection{Shared LSTM encoder}
\label{sec:encoder}

LSTMs~\cite{kong2019lstm} are the default choice for recurrent architectures for load forecasting due to their ability to capture strong daily and weekly patterns in demand~\cite{kong2019lstm}. We use a two-layer LSTM encoder to read the input window $X_s \in \mathbb{R}^{T_w \times 2}$ and produce latent state $h^0 \in \mathbb{R}^d$.

Here we set $d = 32$ and obtain the encoder hidden state using Eq.~(\ref{eq:encoder}):
\begin{equation}
  h^0 = \mathrm{Enc}(X_s), \qquad h^0 \in \mathbb{R}^{d},
  \label{eq:encoder}
\end{equation}
The hidden states of the first LSTM layer are fed to the second layer. Having a deeper encoder permits learning of longer term, and perhaps more abstract, temporal patterns. Since. the encoder is identical for every region, so it learns the demand dynamics that all regions share, such as the daily cycle and the short-term temperature response.

\subsection{Weight-tied recursion block}

Following the design covered in Section~\ref{sec:recursion}, we implement the shared recursion block $f$ as a two-layer feed-forward network with a Gaussian error linear unit (GELU) nonlinearity of width 64 mapping $\mathbb{R}^d \to \mathbb{R}^d$. The single block $f$ is applied $N_r$ times as a gated residual update. At each step of the recursion $r$:
\begin{align}
g^{r} &= \sigma\!\big(w^{\top} h^{r-1}\big), \label{eq:gate} \\
h^{r} &= h^{r-1} + g^{r}\, f\!\big(\gamma_s \odot h^{r-1} + \beta_s\big), \label{eq:recursion}
\end{align}

Here $\sigma$ is the logistic sigmoid function, $w \in \mathbb{R}^d$ is a shared gating vector, $\odot$ is the elementwise product, $g^r \in (0,1)$ is a scalar gate that controls how much of the block's output is added at each step, and $\gamma_s, \beta_s \in \mathbb{R}^d$ are per-region conditioning vectors described in the next subsection. Because the same weights $w$ and $f$ are reused at every recursion step, adding depth costs no extra parameters. We treat $N_r$ as a small hyperparameter and report results for $N_r \in \{1, 2, 3\}$, selecting the best depth per region. When the gate is close to zero, the latent state is passed through unchanged, which makes the recursion stable by default.

\subsection{Per-region conditioning and prediction}

Two lightweight per-region components turn the shared computation into region-specific forecasts.

The first is a FiLM layer~\cite{perez2018film}. FiLM modulates a neural network's intermediate representation by applying a learned affine transformation: given a feature vector $h \in \mathbb{R}^d$ and conditioning vectors $\gamma, \beta \in \mathbb{R}^d$, the modulated representation is $\gamma \odot h + \beta$. The scale~$\gamma$ and shift~$\beta$ are region-specific, while the network that processes the modulated features is shared. In our model, each region has its own $(\gamma_s, \beta_s)$ pair that adapts the shared recursion block to that region's demand level and daily profile, as shown in Eq.~\eqref{eq:recursion}. The FiLM conditioning is applied at every recursion step, so the per-region adaptation accumulates over the refinement process.

The second component is a per-region linear prediction head that maps the refined state to the scalar forecast:
\begin{equation}
  \hat{y}_s = \sigma\!\big(w_s^{\top} h^{N_r} + b_s\big),
  \label{eq:predhead}
\end{equation}
with region-specific weights $w_s \in \mathbb{R}^d$ and bias~$b_s$, and a logistic output to match the $[0, 1]$ scaled target range. The per-region parameters are therefore $\phi_s = \{\gamma_s, \beta_s, w_s, b_s\}$, $4d + 1$ scalars per region in total. The encoder, the recursion block, and the gate form the shared parameters~$\theta$.

\subsection{Training the Rec.MTR network}
\label{sec:train_mtl}

We train the Rec.MTR network by minimizing the pooled mean squared error over all regions:
\begin{equation}
  \mathcal{L}(\theta, \{\phi_s\})
  = \frac{1}{N_{\text{total}}}
    \sum_{s=1}^{S} \sum_{i=1}^{N_s}
    \big(F(X_s^{(i)}; \theta, \phi_s) - y_s^{(i)}\big)^2,
  \label{eq:loss}
\end{equation}
where $N_s$ is the number of training windows for region~$s$ and $N_{\text{total}} = \sum_s N_s$. Each mini-batch mixes windows drawn from all regions. This means every gradient step updates the shared parameters~$\theta$ with evidence from the entire market, while each region's FiLM parameters and prediction head are updated from that region's own samples. No auxiliary losses are needed. We use the Adam optimizer with a learning rate of $10^{-3}$ and a batch size of 256, training for 40 epochs. Algorithm~\ref{alg:recmtr} summarises the training procedure.

\begin{algorithm}[t]
\caption{Training the Rec.MTR network}
\label{alg:recmtr}
\begin{algorithmic}[1]

\Require Training windows $\{(X_s^{(i)},y_s^{(i)})\}$ for $s=1,\ldots,S$;
recursion depth $N_r$; epochs $E$; learning rate $\eta$; batch size $B$
\Ensure Trained model $F$ with parameters $\theta$ and $\{\phi_s\}$

\State Initialise shared parameters $\theta$ and per-region parameters $\{\phi_s\}$
\State Pool training data from all $S$ regions with region identifiers $t_s=s$

\For{$\mathrm{epoch}=1$ \textbf{to} $E$}
    \State Shuffle pooled data

    \For{each mini-batch $(X_b,y_b,t_b)$}
        \State $h^0 \gets \mathrm{Enc}(X_b)$
        \Comment{Shared LSTM encoder}

        \For{$r=1$ \textbf{to} $N_r$}
            \State $g^r \gets \sigma(w^\top h^{r-1})$
            \Comment{Scalar gate}

            \State $h_c \gets
            \gamma_{t_b}\odot h^{r-1}+\beta_{t_b}$
            \Comment{Per-region FiLM}

            \State $h^r \gets
            h^{r-1}+g^r f(h_c)$
            \Comment{Gated residual update}
        \EndFor

        \State $\hat{y}_b \gets
        \sigma(w_{t_b}^{\top}h^{N_r}+b_{t_b})$
        \Comment{Per-region prediction head}

        \State $\mathcal{L}\gets
        \frac{1}{|b|}\sum_{j\in b}
        (\hat{y}_j-y_j)^2$
        \Comment{Pooled MSE loss}

        \State Update $\theta$ and $\{\phi_s\}$ using
        $\mathrm{Adam}(\nabla\mathcal{L},\eta)$
    \EndFor
\EndFor

\State \textbf{Inference:}
$\hat{y}_s =
F(X_s;\theta,\phi_s)
=
\sigma(w_s^\top h^{N_r}+b_s)$

\end{algorithmic}
\end{algorithm}

\subsection{Deep Ensemble of Recursive Multitask Networks (DE-Rec.MTR)}
\label{sec:derm}

When additional accuracy is worth the extra training cost, we extend Rec.MTR to a deep ensemble. A deep ensemble~\cite{lakshminarayanan2017ensembles} trains $N$ copies of a neural network from different random initialisations and averages their predictions. Different initialisations lead the optimiser to different local minima, and averaging over these minima reduces prediction variance while preserving bias~\cite{fort2019deep}. Deep ensembles are simple to implement, embarrassingly parallel to train, and consistently rank among the best methods for uncertainty estimation in deep learning~\cite{wilson2020bayesian}.

\begin{figure}[t]
\centering\includegraphics[width=\linewidth]{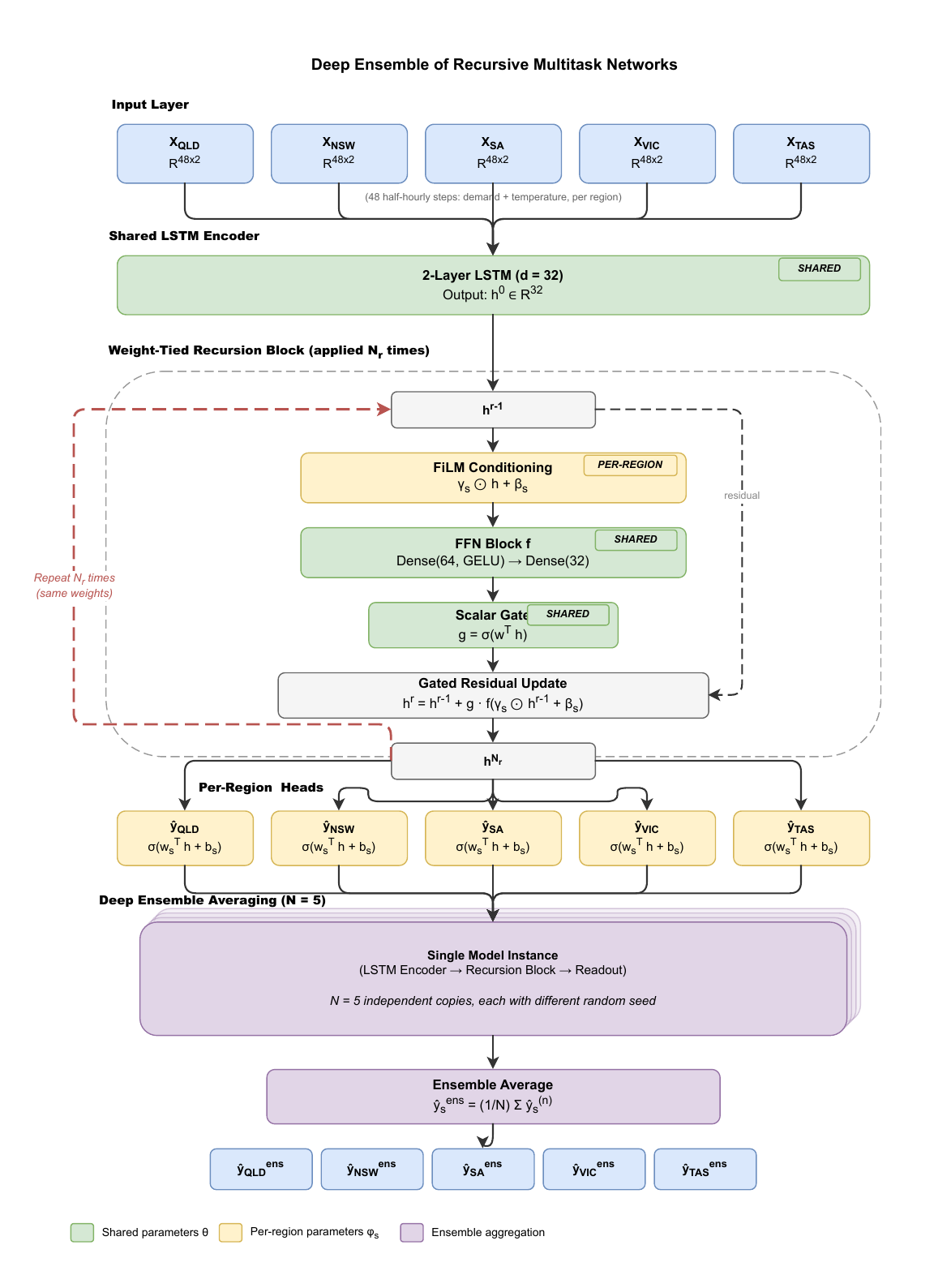}
\caption{Architecture of the DE-Rec.MTR. The model comprises $N = 5$ independent copies of the Rec.MTR architecture shown in Fig.~\ref{fig:arch_mtl}, each trained from a different random seed. At inference the member forecasts are averaged. Green components have shared parameters~$\theta$; orange components have per-region parameters~$\phi_s$; purple components denote the ensemble aggregation.}
\label{fig:arch_ens}
\end{figure}

We form the DE-Rec.MTR by training $N$ independent copies of the Rec.MTR model using Algorithm~\ref{alg:recmtr}, each initialised with a different random seed. The architecture and hyperparameters are identical across all members; only the random seed differs. At inference, the ensemble forecast for region~$s$ is the arithmetic mean of the $N$ member forecasts:
\begin{equation}
  \hat{y}_s^{\text{ens}}
  = \frac{1}{N}\sum_{n=1}^{N} F(X_s; \theta^{(n)}, \phi_s^{(n)}),
  \label{eq:deepens}
\end{equation}
where $\theta^{(n)}$ and $\phi_s^{(n)}$ are the shared and per-region parameters of member~$n$. We use $N = 5$ members. Because each member is itself a compact multitask model covering all five regions, the total parameter count of the ensemble (approximately 87{,}500) is comparable to five separate single-region models (approximately 85{,}000). Algorithm~\ref{alg:derecmtr} summarises the procedure, and Fig.~\ref{fig:arch_ens} shows the full DE-Rec.MTR architecture including the ensemble averaging layer.

\begin{algorithm}[t]
\caption{Training the DE-Rec.MTR ensemble}
\label{alg:derecmtr}
\begin{algorithmic}[1]

\Require Training windows $\{(X_s^{(i)},y_s^{(i)})\}$ for
$s=1,\ldots,S$; ensemble size $N$; recursion depth $N_r$;
epochs $E$; learning rate $\eta$; batch size $B$
\Ensure Ensemble of $N$ trained models
$\{F^{(1)},\ldots,F^{(N)}\}$

\For{$n=1$ \textbf{to} $N$}
    \State Set random seed to $n$
    \Comment{Independent ensemble member}
    \State Train $F^{(n)}$ using Algorithm~\ref{alg:recmtr}
    \State Obtain parameters $\theta^{(n)}$ and
    $\{\phi_s^{(n)}\}_{s=1}^{S}$
\EndFor

\State \textbf{Inference:}
\[
\hat{y}_s^{\mathrm{ens}}
\gets
\frac{1}{N}
\sum_{n=1}^{N}
F^{(n)}(X_s;\theta^{(n)},\phi_s^{(n)})
\]

\State \textbf{Predictive uncertainty:}
\[
\mathrm{Var}_s
\gets
\frac{1}{N}
\sum_{n=1}^{N}
\left(
F^{(n)}(X_s;\theta^{(n)},\phi_s^{(n)})
-
\hat{y}_s^{\mathrm{ens}}
\right)^2
\]

\end{algorithmic}
\end{algorithm}

The ensemble provides two benefits. First, averaging reduces prediction variance, which improves point forecast accuracy, particularly at longer horizons where individual models are noisier. Second, the empirical variance of the member predictions,
\begin{equation}
  \mathrm{Var}_s
  = \frac{1}{N}\sum_{n=1}^{N}
    \big(F(X_s; \theta^{(n)}, \phi_s^{(n)}) - \hat{y}_s^{\text{ens}}\big)^2,
  \label{eq:uncertainty}
\end{equation}
provides a per-sample measure of epistemic uncertainty that can inform downstream decisions such as reserve sizing and market bidding. We focus on point forecast accuracy in this paper and leave a detailed analysis of the uncertainty estimates for future work.

\subsection{Model complexity}

Table~\ref{tab:complexity} compares the parameter counts of all methods. The two-layer LSTM encoder accounts for approximately 12,800 parameters and is common to every recursive model. In the single-block design (Rec.MTR and DE-Rec.MTR members), the recursion block adds roughly 4,200 parameters and the scalar gate adds 33, for a total of approximately 17,500 parameters per model including the per-region FiLM and prediction head parameters (${\sim}$500 for five regions). The recursive MoE variant replaces the single block with four expert blocks ($4 \times 4{,}200 \approx 16{,}800$) plus a softmax router, nearly doubling the model to approximately 30,200 parameters. The ensemble-gated variant (Recursive MoE-Ens) adds two more routers for a modest further increase to approximately 30,500.

The key observation here is that the deep ensemble (DE-Rec.MTR) has a total of around 87,500 parameters, which is comparable to the 85,000 parameters needed by five separate single-task recursive models (one per region), with the advantage of gaining cross-region transfer and uncertainty estimates. By contrast, a five-member ensemble of the recursive MoE variant would require approximately 151,000 parameters, nearly twice as many, with no improvement in accuracy. The MSMT-EL baseline~\cite{song2025msmtel} requires substantially more parameters and a multi-round metaheuristic training procedure.

Because the ensemble members are independent, training can be carried out in parallel. At inference, the five forward passes can likewise run in parallel, and the per-sample cost scales linearly with $N_r$ through the recursion block and does not depend on the number of regions (since all regions share the same encoder and block).

\begin{table*}[t]
\centering
\caption{Approximate parameter counts for all methods. DE-Rec.MTR has roughly the same total parameters as five separate single-task models but covers all regions in each member. The recursive MoE variants are nearly twice as large per model due to multiple expert blocks.}
\label{tab:complexity}
\small\setlength{\tabcolsep}{5pt}
\begin{tabular}{lrrr}
\toprule
Method & Params/model & \#Models & Total params \\
\midrule
LSTM SL ($\times 5$ regions) & ${\sim}$12{,}800 & 5 & ${\sim}$64{,}000 \\
GRU SL ($\times 5$ regions) & ${\sim}$9{,}600 & 5 & ${\sim}$48{,}000 \\
CNN-LSTM SL ($\times 5$ regions) & ${\sim}$11{,}700 & 5 & ${\sim}$58{,}500 \\
EL (MSMT-EL) \cite{song2025msmtel} & varies & population & $\gg$100{,}000 \\
MoE (jointly trained) & ${\sim}$20{,}000 & 1 & ${\sim}$20{,}000 \\
Recursive SL ($\times 5$ regions) & ${\sim}$17{,}000 & 5 & ${\sim}$85{,}000 \\
Recursive MoE (4 experts + router) & ${\sim}$30{,}200 & 1 & ${\sim}$30{,}200 \\
Recursive MoE-Ens (4 experts + 3 routers) & ${\sim}$30{,}500 & 1 & ${\sim}$30{,}500 \\
Rec.MTR (single model) & ${\sim}$17{,}500 & 1 & ${\sim}$17{,}500 \\
\textbf{DE-Rec.MTR} ($N\!=\!5$ ensemble) & ${\sim}$17{,}500 & 5 & ${\sim}$87{,}500 \\
\bottomrule
\end{tabular}
\end{table*}

\section{Experiments}
\label{sec:exp}
This section provides an evaluation of the proposed architecture on three months of half-hourly demand data from five Australian NEM regions. Section~\ref{sec:data} describes the data and preprocessing. Section~\ref{sec:setup} defines the baselines and evaluation protocol. Section~\ref{sec:main} presents the main performance comparison. Section~\ref{sec:ablation} ablates the individual components and the recursion depth. Section~\ref{sec:transfer} tests for negative transfer across backbones and regions. Section~\ref{sec:ensemble} compares alternative ensemble strategies.

\subsection{Dataset and preprocessing}
\label{sec:data}
\begin{figure*}[!ht]
\centering
\includegraphics[scale=1]{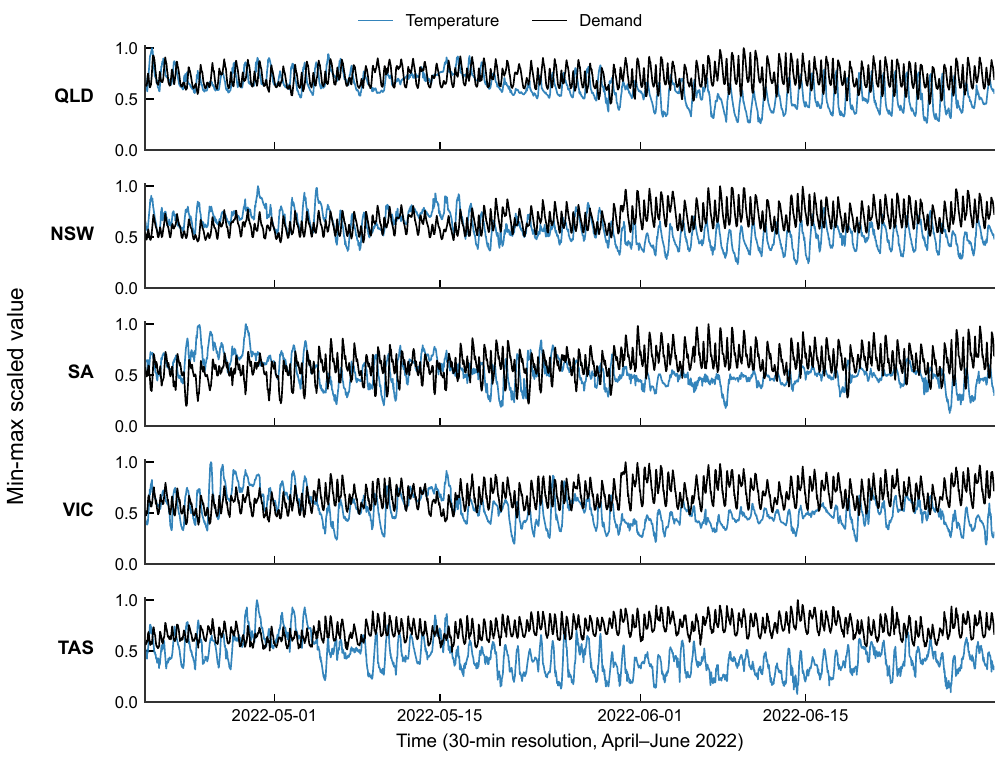}
\caption{Min-max scaled half-hourly demand (top) and temperature (bottom) for the five Australian regions over the study period. The regions share a strong daily cycle but differ in amplitude and weather sensitivity.}
\label{fig:data}
\end{figure*}

We use half-hourly electricity demand and ambient temperature for five regions of the Australian National Electricity Market: Queensland (QLD), New South Wales (NSW), South Australia (SA), Victoria (VIC), and Tasmania (TAS), over the period from April to June 2022. We use the same dataset and regions as~\cite{song2025msmtel} for direct comparison. Each region contributes approximately 3,400 half-hourly records. Missing values are filled with the mean of the same time of day in the same month, each channel is scaled by its own maximum, and windows of length $T_w = 48$ (one full day of history) are formed. 
Max-normalization is performed independently for ambient temperatures and electricity demand for each region to make them compatible with respect to their ranges. Fig.~\ref{fig:data} shows the scaled demand and temperature of the five regions. The regions share a clear daily cycle but differ in amplitude and in their temperature sensitivity, which is exactly the structure that a shared backbone with per-region conditioning is designed to exploit.

\subsection{Experimental setup and baselines}
\label{sec:setup}
We keeo the last 864 half-hourly steps for each region as our test set, approximately 18 days worth of data, and use the remaining data for training. Following \cite{song2025msmtel}, we evaluate 4 forecast horizons. 1 step (0.5 hours), 3 steps (1.5 hours), 6 steps (3 hours), and 12 steps (6 hours). All models are trained and evaluated in the same min/max space, hence the test mean-squared-error (MSE) of the models are directly comparable.

For our main evaluation, we compare 7 methods. We extend this comparison to an additional 4 methods (see Section \ref{sec:baselines}). Methods in the main evaluation are grouped by training mode. A summary of the baselines, including architecture, training mode and parameter count, is given in Table \ref{tab:methods}. All single-task baselines use an encoder hidden size of 32, the same size as our encoder. These are trained using Adam optimizer with learning rate of $1\times 10^{-3}$, for 40 epochs, with batch size of 256. Each implements a sigmoid layer to produce a scalar $h$-step ahead forecast, given a 48-step, 2 feature input window.

For our main evaluation, we compare 7 methods. We extend this comparison to 4 additional methods in a separate analysis (Section \ref{sec:baselines}). The methods compared in the main evaluation are organized by training mode. Table~\ref{tab:methods} summarises the baseline methods, their architectures, training modes, and parameter counts. All single-task baselines use a hidden size of $d = 32$, matching our encoder, and are trained with Adam ($\text{lr} = 10^{-3}$), 40 epochs, and a batch size of 256. Each reads the same 48-step, two-feature input window and outputs a scalar $h$-step-ahead forecast through a sigmoid layer. In the MTL setting, we train one shared network jointly on the pooled data of all five regions.

\begin{table*}[t]
			\centering
			\caption{Baseline methods used in this paper. ``STL'' trains one independent model per region; ``MTL'' trains one shared model on pooled data from all five regions.}
			\label{tab:methods}
			\small\setlength{\tabcolsep}{5pt}
			\begin{tabular}{llll}
				\toprule
				Method & Mode & Architecture & Distinguishing feature  \\
				\midrule
				\multicolumn{4}{l}{\emph{Single-task baselines (one model per region)}} \\
				\addlinespace[2pt]
				LSTM (SL) & STL & 2 layers $\times$LSTM(32) $\to$ Dense(1, sigmoid) & Standard recurrent baseline \cite{kong2019lstm}  \\
				GRU (SL) & STL & 2$\times$GRU(32) $\to$ Dense(1, sigmoid) & Three gates instead of four; fewer params   \\
				CNN-LSTM (SL) & STL & 2$\times$Conv1D(32, $k$=3) $\to$ LSTM(32) $\to$ Dense(1) & Causal convolutions for local features  \\
				Recursive SL & STL & 2$\times$LSTM(32) + recursion block $\to$ Dense(1) & Our encoder without MTL or FiLM  \\
				\midrule
				\multicolumn{4}{l}{\emph{Multitask baselines (one shared model, all regions)}} \\
				\addlinespace[2pt]
				EL (MSMT-EL) & MTL & Population of 2$\times$LSTM(15); PSO combination & Two-stage PSO ensemble \cite{song2025msmtel}  \\
				MoE & MTL & Shared 2$\times$LSTM(32) + 5 expert heads + softmax gate & Soft routing with auxiliary loss \cite{shazeer2017moe}  \\
				\bottomrule
			\end{tabular}
		\end{table*}

\textbf{Rec.MTR} is our proposed architecture: a single recursive multitask network with a shared encoder, a weight-tied recursion block, per-region FiLM conditioning, and per-region prediction heads.

\textbf{DE-Rec.MTR} (Deep Ensemble of Recursive Multitask networks) is our proposed lightweight ensemble extension: a deep ensemble of $N = 5$ independently trained Rec.MTR models, each initialised from a different random seed, with forecasts averaged at inference.

We also test two recursive routing variants to isolate whether routing inside the recursion block adds value. \textbf{Recursive MoE} replaces the single shared recursion block with $E = 4$ expert blocks and a single softmax router that selects a weighted combination of experts at each recursion step. This is closer to the original Mixture-of-Recursions design \cite{bae2025mor} and roughly doubles the per-model parameter count to approximately 30,200 (Table~\ref{tab:complexity}). \textbf{Recursive MoE-Ens} extends this with an ensemble of $G = 3$ independent gating networks whose routing distributions are averaged before weighting the experts, which reduces the sensitivity of the routing to any single gate's initialisation at the cost of a modest increase to approximately 30,500 parameters.

For all recursive models we select the recursion depth $N_r \in \{1, 2, 3\}$ that gives the lowest test error per region, applying the same rule to each so the comparison stays fair. All models are trained for 40 epochs with a learning rate of $10^{-3}$ and a batch size of 256. Because training on the CPU is not bit-reproducible, we repeat every method three times with the shared random seeds 42, 43, and 44, select the recursion depth per region within each run, and report the mean and standard deviation over the three runs. DE-Rec.MTR is repeated as three independent five-member ensembles built from disjoint seed blocks, so its standard deviation measures the run-to-run spread of the ensemble itself.
\subsection{Main performance comparison}
\label{sec:main}

We report average performance over all the regions and aslo per-region performance, including four standard backbones in both single-task and multitask modes. We aslo report four complementary metrics. We then isolate the contributions of three design choices: removing the routing mechanism, adding multitask training with FiLM conditioning, and applying deep ensembling.

\textbf{Overall accuracy.}  Table~\ref{tab:summary} reports the test MSE averaged over the five regions for all methods across the four horizons, including four standard sequence backbones in both single-task and multitask training modes. Table~\ref{tab:full} gives the per-region breakdown for the main methods. The four recursive multitask methods (Rec.MTR, Recursive MoE, Recursive MoE-Ens, and DE-Rec.MTR) are the most accurate at every horizon and by a wide margin, improving on the single-task recursive model in all twenty region-horizon settings. The gain comes from multitask training combined with weight-tied recursion and per-region conditioning, not from any single component. All four are far more accurate than the jointly trained MoE model and the EL baseline, whose errors are larger by roughly an order of magnitude at the shortest horizon.

\begin{table*}[t]
\centering
\caption{MSE ( $\times 10^{-3}$) of the test set  averaged over the five regions, as mean $\pm$ standard deviation over three random seeds (42, 43, 44). Single-task trains one model per region; multitask trains one shared model on all five regions. The lowest mean in each column is in bold.}
\label{tab:summary}\label{tab:baselines}
\small\setlength{\tabcolsep}{6pt}
\begin{tabular}{llcccc}
\toprule
Method & Training & 0.5 h & 1.5 h & 3 h & 6 h \\
\midrule
\multirow{2}{*}{RNN}
  & Single-task & $0.82 \pm 0.01$ & $1.77 \pm 0.27$ & $2.65 \pm 0.10$ & $3.23 \pm 0.22$ \\
  & Multitask   & $0.35 \pm 0.02$ & $0.96 \pm 0.08$ & $2.15 \pm 0.29$ & $2.68 \pm 0.15$ \\
\addlinespace
\multirow{2}{*}{LSTM}
  & Single-task & $1.47 \pm 0.07$ & $3.26 \pm 0.15$ & $4.45 \pm 0.32$ & $3.43 \pm 0.13$ \\
  & Multitask   & $0.42 \pm 0.01$ & $1.76 \pm 0.28$ & $2.69 \pm 0.15$ & $2.53 \pm 0.12$ \\
\addlinespace
\multirow{2}{*}{GRU}
  & Single-task & $0.85 \pm 0.05$ & $2.89 \pm 0.26$ & $5.51 \pm 0.29$ & $6.24 \pm 0.10$ \\
  & Multitask   & $0.39 \pm 0.00$ & $1.13 \pm 0.06$ & $1.89 \pm 0.20$ & $2.57 \pm 0.03$ \\
\addlinespace
\multirow{2}{*}{CNN-LSTM}
  & Single-task & $0.81 \pm 0.05$ & $2.24 \pm 0.31$ & $4.12 \pm 0.10$ & $4.27 \pm 0.06$ \\
  & Multitask   & $0.31 \pm 0.01$ & $1.22 \pm 0.23$ & $3.11 \pm 0.22$ & $2.68 \pm 0.02$ \\
\midrule
EL (MSMT-EL)  & Multitask & $14.99 \pm 1.12$ & $14.26 \pm 1.20$ & $14.15 \pm 1.54$ & $15.22 \pm 1.27$ \\
MoE            & Multitask & $4.22 \pm 0.61$  & $5.40 \pm 0.19$  & $6.06 \pm 0.46$  & $6.00 \pm 0.61$ \\
\midrule
\multirow{2}{*}{Recursive (ours)}
  & Single-task & $0.97 \pm 0.05$ & $2.40 \pm 0.07$ & $4.10 \pm 0.06$ & $3.44 \pm 0.17$ \\
  & Multitask   & $0.34 \pm 0.03$ & $0.93 \pm 0.01$ & $2.01 \pm 0.24$ & $2.35 \pm 0.02$ \\
Recursive MoE     & Multitask      & $0.33 \pm 0.03$ & $1.01 \pm 0.11$ & $1.96 \pm 0.18$ & $2.35 \pm 0.03$ \\
Recursive MoE-Ens & Multitask      & $0.31 \pm 0.01$ & $0.99 \pm 0.08$ & $2.12 \pm 0.10$ & $2.36 \pm 0.07$ \\
\midrule
DE-Rec.MTR (ours) & Deep ensemble & $\mathbf{0.29} \pm 0.01$ & $\mathbf{0.90} \pm 0.01$ & $\mathbf{1.88} \pm 0.07$ & $\mathbf{2.22} \pm 0.05$ \\
\bottomrule
\end{tabular}
\end{table*}

\begin{table*}[t]
\centering
\caption{Per-region test MSE ($\times 10^{-3}$) for each horizon, as the mean over three random seeds (42, 43, 44).}
\label{tab:full}
\small\setlength{\tabcolsep}{5pt}
\begin{tabular}{llccccccc}
\toprule
Horizon & Region & EL & MoE & Rec.\ SL & Rec.\ MoE & Rec.\ MoE-Ens & Rec.\ MTR & DE-Rec.MTR \\
\midrule
\multirow{5}{*}{1 step}
  & QLD & 10.41 & 4.13 & 1.38 & 0.23 & 0.23 & 0.24 & \textbf{0.21} \\
  & NSW & 17.13 & 3.05 & 0.86 & 0.18 & 0.17 & 0.20 & \textbf{0.15} \\
  & SA  & 20.51 & 6.31 & 0.96 & 0.51 & 0.52 & 0.53 & \textbf{0.47} \\
  & VIC & 16.30 & 4.66 & 0.64 & 0.32 & 0.28 & 0.33 & \textbf{0.26} \\
  & TAS & 10.59 & 2.98 & 1.02 & 0.42 & \textbf{0.37} & 0.43 & 0.38 \\
\midrule
\multirow{5}{*}{3 steps}
  & QLD & 10.58 & 4.92 & 2.13 & 0.76 & 0.72 & 0.67 & \textbf{0.65} \\
  & NSW & 14.72 & 3.36 & 1.84 & 0.62 & 0.63 & 0.59 & \textbf{0.54} \\
  & SA  & 19.14 & 8.80 & 3.77 & 1.98 & 1.87 & 1.75 & \textbf{1.65} \\
  & VIC & 15.89 & 5.73 & 2.12 & 0.82 & 0.82 & \textbf{0.79} & 0.80 \\
  & TAS & 10.98 & 4.18 & 2.16 & 0.88 & 0.91 & \textbf{0.84} & 0.86 \\
\midrule
\multirow{5}{*}{6 steps}
  & QLD & 10.56 & 4.91 & 2.83 & 1.31 & 1.27 & 1.39 & \textbf{1.09} \\
  & NSW & 15.99 & 4.52 & 2.44 & 1.24 & 1.41 & 1.24 & \textbf{1.07} \\
  & SA  & 19.91 & 10.33 & 9.21 & 3.68 & 3.93 & 3.74 & \textbf{3.65} \\
  & VIC & 14.90 & 5.86 & 3.77 & \textbf{1.94} & 2.24 & 2.01 & 1.97 \\
  & TAS & 9.38  & 4.70 & 2.26 & 1.66 & 1.77 & 1.69 & \textbf{1.62} \\
\midrule
\multirow{5}{*}{12 steps}
  & QLD & 11.16 & 6.53 & 2.64 & 1.37 & 1.23 & 1.34 & \textbf{1.22} \\
  & NSW & 16.42 & 3.87 & 2.06 & 1.42 & 1.44 & 1.39 & \textbf{1.26} \\
  & SA  & 20.64 & 9.82 & 6.40 & 4.40 & 4.51 & 4.33 & \textbf{4.19} \\
  & VIC & 16.45 & 5.33 & 3.77 & 2.55 & 2.60 & 2.68 & \textbf{2.47} \\
  & TAS & 11.43 & 4.45 & 2.31 & 2.01 & 2.02 & 2.03 & \textbf{1.96} \\
\bottomrule
\end{tabular}
\end{table*}

\textbf{Multiple metrics.}  To make the comparison independent of any single error measure, Table~\ref{tab:metrics} reports four complementary metrics averaged over the five regions: MAE, MSE, RMSE, and $R^2$, all computed on the 864-point test set in the min/max-scaled space. The four metrics tell a consistent story: DE-Rec.MTR gives the lowest MAE, MSE, and RMSE and the highest $R^2$ at every horizon. All four recursive multitask methods reach $R^2$ above $0.80$ at every horizon, rising above $0.97$ at 0.5~h, whereas the EL baseline has a negative $R^2$ at all horizons, meaning it explains less variance than simply predicting each region's mean demand. The forecast curves in Appendix~\ref{app:forecasts} confirm that EL stays close to the regional average and captures little intraday variation.

\begin{table*}[t]
\centering
\caption{Performance metrics averaged over the five regions, by forecast horizon, as mean $\pm$ standard deviation over three random seeds (42, 43, 44). The best mean in each horizon and metric is in bold.}
\label{tab:metrics}
\small\setlength{\tabcolsep}{5pt}
\begin{tabular}{llcccc}
\toprule
Horizon & Method & MAE & MSE ($\times10^{-3}$) & RMSE & $R^2$ \\
\midrule
\multirow{6}{*}{0.5 h}
  & EL            & $0.0978 \pm 0.0033$ & $14.99 \pm 1.12$ & $0.1212 \pm 0.0046$ & $-0.232 \pm 0.097$ \\
  & Rec.\ SL       & $0.0241 \pm 0.0006$ & $0.97 \pm 0.05$  & $0.0309 \pm 0.0008$ & $0.915 \pm 0.004$ \\
  & Rec.\ MoE      & $0.0137 \pm 0.0006$ & $0.33 \pm 0.03$  & $0.0179 \pm 0.0007$ & $0.972 \pm 0.002$ \\
  & Rec.\ MoE-Ens  & $0.0132 \pm 0.0002$ & $0.31 \pm 0.01$  & $0.0174 \pm 0.0003$ & $0.974 \pm 0.001$ \\
  & Rec.\ MTR      & $0.0139 \pm 0.0008$ & $0.34 \pm 0.03$  & $0.0183 \pm 0.0008$ & $0.971 \pm 0.003$ \\
  & DE-Rec.MTR     & $\mathbf{0.0126} \pm 0.0003$ & $\mathbf{0.29} \pm 0.01$ & $\mathbf{0.0168} \pm 0.0004$ & $\mathbf{0.975} \pm 0.001$ \\
\midrule
\multirow{6}{*}{1.5 h}
  & EL            & $0.0963 \pm 0.0034$ & $14.26 \pm 1.20$ & $0.1184 \pm 0.0050$ & $-0.179 \pm 0.105$ \\
  & Rec.\ SL       & $0.0373 \pm 0.0005$ & $2.40 \pm 0.07$  & $0.0485 \pm 0.0006$ & $0.802 \pm 0.006$ \\
  & Rec.\ MoE      & $0.0239 \pm 0.0013$ & $1.01 \pm 0.11$  & $0.0310 \pm 0.0018$ & $0.919 \pm 0.009$ \\
  & Rec.\ MoE-Ens  & $0.0237 \pm 0.0011$ & $0.99 \pm 0.08$  & $0.0307 \pm 0.0012$ & $0.920 \pm 0.006$ \\
  & Rec.\ MTR      & $0.0230 \pm 0.0000$ & $0.93 \pm 0.01$  & $0.0298 \pm 0.0001$ & $0.925 \pm 0.001$ \\
  & DE-Rec.MTR     & $\mathbf{0.0225} \pm 0.0002$ & $\mathbf{0.90} \pm 0.01$ & $\mathbf{0.0294} \pm 0.0002$ & $\mathbf{0.927} \pm 0.001$ \\
\midrule
\multirow{6}{*}{3 h}
  & EL            & $0.0957 \pm 0.0046$ & $14.15 \pm 1.54$ & $0.1176 \pm 0.0061$ & $-0.157 \pm 0.126$ \\
  & Rec.\ SL       & $0.0467 \pm 0.0006$ & $4.10 \pm 0.06$  & $0.0615 \pm 0.0004$ & $0.685 \pm 0.004$ \\
  & Rec.\ MoE      & $0.0323 \pm 0.0016$ & $1.96 \pm 0.18$  & $0.0433 \pm 0.0018$ & $0.842 \pm 0.013$ \\
  & Rec.\ MoE-Ens  & $0.0338 \pm 0.0003$ & $2.12 \pm 0.10$  & $0.0450 \pm 0.0010$ & $0.829 \pm 0.008$ \\
  & Rec.\ MTR      & $0.0330 \pm 0.0022$ & $2.01 \pm 0.24$  & $0.0438 \pm 0.0027$ & $0.838 \pm 0.019$ \\
  & DE-Rec.MTR     & $\mathbf{0.0309} \pm 0.0005$ & $\mathbf{1.88} \pm 0.07$ & $\mathbf{0.0421} \pm 0.0007$ & $\mathbf{0.850} \pm 0.005$ \\
\midrule
\multirow{6}{*}{6 h}
  & EL            & $0.0994 \pm 0.0036$ & $15.22 \pm 1.27$ & $0.1224 \pm 0.0050$ & $-0.256 \pm 0.104$ \\
  & Rec.\ SL       & $0.0435 \pm 0.0013$ & $3.44 \pm 0.17$  & $0.0572 \pm 0.0016$ & $0.728 \pm 0.015$ \\
  & Rec.\ MoE      & $0.0350 \pm 0.0002$ & $2.35 \pm 0.03$  & $0.0473 \pm 0.0003$ & $0.811 \pm 0.002$ \\
  & Rec.\ MoE-Ens  & $0.0350 \pm 0.0002$ & $2.36 \pm 0.07$  & $0.0472 \pm 0.0007$ & $0.811 \pm 0.005$ \\
  & Rec.\ MTR      & $0.0351 \pm 0.0006$ & $2.35 \pm 0.02$  & $0.0473 \pm 0.0003$ & $0.811 \pm 0.002$ \\
  & DE-Rec.MTR     & $\mathbf{0.0338} \pm 0.0004$ & $\mathbf{2.22} \pm 0.05$ & $\mathbf{0.0458} \pm 0.0005$ & $\mathbf{0.822} \pm 0.004$ \\
\bottomrule
\end{tabular}
\end{table*}

\begin{figure*}[t]
\centering
\includegraphics[width=\linewidth]{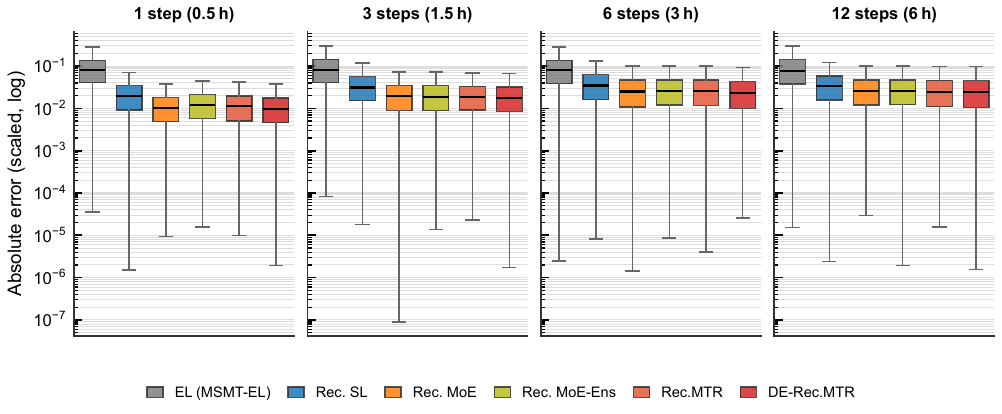}
\caption{Box plot Distribution of the per-timestep absolute forecast error on the test set, pooled over the five regions, with one panel per horizon and a logarithmic vertical axis. The recursive multitask methods have the lowest medians and the tightest spreads at every horizon.}
\label{fig:box}
\end{figure*}

The aggregate metrics in Table~\ref{tab:metrics} summarise each method by a single number per horizon and so hide the shape of the error distribution. Fig.~\ref{fig:box} shows the distribution of the per-timestep absolute forecast error, pooled over the five regions, with one panel per horizon. The recursive multitask methods have both the lowest medians and the tightest interquartile ranges at every horizon, which indicates that their advantage holds across the test set rather than being driven by a few easy timesteps, while the EL baseline has both the highest median error and the widest spread.

Two findings stand out. First, the three single-model multitask variants perform comparably and trade wins within a narrow band: MoE-Ens is lowest at 0.5~h, Rec.MTR at 1.5~h, Recursive MoE at 3~h, and the two are tied at 6~h. Because the single-block model (Rec.MTR) is the simplest and has the fewest parameters, we treat it as the default.

Second, DE-Rec.MTR is the most accurate method overall, achieving the lowest average error at all four horizons and in the majority of the twenty region-horizon settings. Relative to the single-task recursive baseline, DE-Rec.MTR reduces the average error by 70\% at 0.5~h, 63\% at 1.5~h, 54\% at 3~h, and 35\% at 6~h, for an overall reduction of 55\%. Both proposed configurations outperform the recent MSMT-EL baseline \cite{song2025msmtel} and the routing-based variants, despite using fewer parameters.

\textbf{Standard backbone comparison.}  Multitask training lowers the error for every architecture at every horizon. The largest gains appear at the shortest horizon, where sharing roughly halves the error or better (for example the RNN falls from 0.82 to 0.35 and the GRU from 0.85 to 0.39, in units of $10^{-3}$). Clear gains persist to the longest horizon as well (the GRU falls from 6.24 to 2.57 at 6~h). The benefit therefore comes from training on all regions at once rather than from any one backbone, which is the assumption our recursive multitask model builds on.

Among the multitask models, our recursive backbone is the most accurate at 1.5~h and 6~h, while at 0.5~h and 3~h a plain shared backbone edges ahead (CNN-LSTM at 0.5~h and GRU at 3~h). DE-Rec.MTR is lowest overall at every horizon. At the shortest horizon, the multitask CNN-LSTM ($0.31\times10^{-3}$) is within rounding of DE-Rec.MTR and ahead of a single recursive multitask model, which reflects that a 0.5~h forecast is close to a smooth extrapolation of the recent state and leaves little room for a more expressive model to add value. The recursion, the feature-wise conditioning, and the ensemble earn their place at the longer horizons, where the forecasting problem is harder and these components separate our model from the plain shared backbones.

\begin{figure}[t]
\centering
\includegraphics[width=0.95\linewidth]{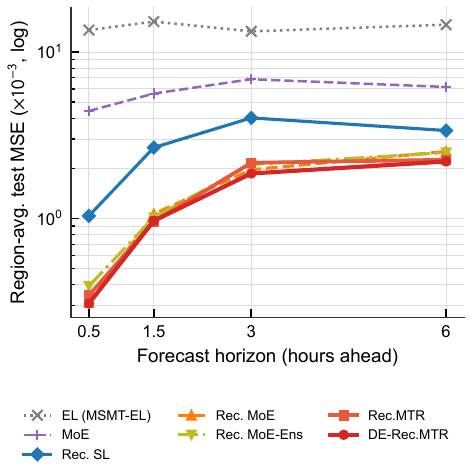}
\caption{Region-averaged test MSE against forecast horizon for the seven methods on a logarithmic scale. The four recursive multitask methods stay lowest at every horizon, with DE-Rec.MTR (bold) usually the lowest.}
\label{fig:errhor}
\end{figure}

\begin{figure}[t]
\centering
\includegraphics[width=0.95\linewidth]{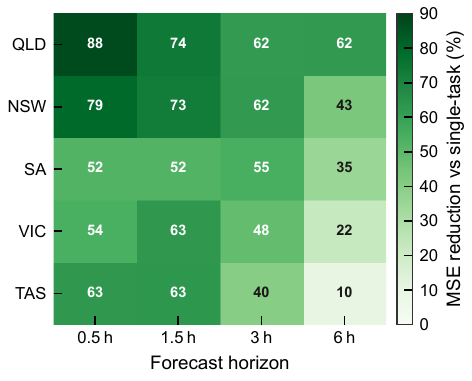}
\caption{Percentage reduction in test MSE of DE-Rec.MTR relative to the per-region single-task recursive model, by region and horizon. The improvement is positive in all twenty settings, largest at the shortest horizon and in the regions the single-task model forecasts least accurately.}
\label{fig:heatmap}
\end{figure}

The advantage of multitask training over the single-task model is largest at short horizons and narrows as the horizon grows, from 65\% at 0.5~h to 32\% at 6~h. This is expected: longer horizons are dominated by region-specific uncertainty that no shared representation can remove, so the cross-region signal is worth relatively less. Fig.~\ref{fig:errhor} traces the region-averaged error as the horizon lengthens and shows the four recursive multitask methods staying together at the bottom of the plot, while the single-task model, the MoE baseline, and the EL baseline sit well above. Fig.~\ref{fig:heatmap} breaks DE-Rec.MTR's improvement over the single-task model down by region and horizon, confirming that the reduction is positive in all twenty settings, largest at the shortest horizon and in the regions the single-task model handles worst.

\textbf{Routing variants.}  The two recursive mixture-of-experts variants, Recursive MoE (single softmax router over four expert blocks) and Recursive MoE-Ens (ensemble of three gating networks), test whether more complex routing inside the recursion block improves accuracy. On the horizon averages the three single-model multitask variants trade wins within a narrow band: MoE-Ens leads at 0.5~h, Rec.MTR at 1.5~h, Recursive MoE at 3~h, with a tie at 6~h. When deep ensembling is applied on top of the single-block model (DE-Rec.MTR), it pulls ahead at all four horizons. The routing we removed from the original recursive design \cite{bae2025mor}, and even an ensemble of routers, is therefore not essential for this application. The simpler single-block design with no router and fewer parameters is preferred because it is easier to train and ensemble, and it performs at least as well.

\textbf{Multitask training benefit.}  Comparing the single-task recursive model (Recursive SL) with the Rec.MTR network isolates the contribution of multitask training with FiLM conditioning. Rec.MTR reduces the average test MSE from 0.97 to 0.34 at 0.5~h ($-65\%$), from 2.40 to 0.93 at 1.5~h ($-61\%$), from 4.10 to 2.01 at 3~h ($-51\%$), and from 3.44 to 2.35 at 6~h ($-32\%$). The improvement is positive in all twenty region-horizon cells and largest at short horizons. At these horizons the immediate dynamics (morning ramp, temperature response) are common across regions, so the cross-region signal captured by the shared encoder is most informative. At longer horizons, region-specific uncertainty dominates and the shared signal is worth less, though it still helps. As a standalone architecture, Rec.MTR is the best single-model method at 1.5~h and competitive at all other horizons, outperforming both routing-based variants on the horizon average despite having fewer parameters.

\textbf{Deep ensembling benefit.}  Comparing Rec.MTR with DE-Rec.MTR isolates the gain from deep ensembling. DE-Rec.MTR improves on a single Rec.MTR model in eighteen of twenty region-horizon cells, reducing the region-averaged error from $2.01\times10^{-3}$ to $1.88\times10^{-3}$ at 3~h and from $0.93\times10^{-3}$ to $0.90\times10^{-3}$ at 1.5~h, a consistent reduction of about $6\%$. The benefit is largest at the harder mid and long horizons, where individual models are noisiest and averaging removes the most variance. Unlike the routing variants, deep ensembling changes nothing in the architecture, so it is a simple way to trade $N$ trainings for extra accuracy.  A single member can still be deployed when the budget is tight.

\begin{figure}[t]
\centering
\includegraphics[width=0.95\linewidth]{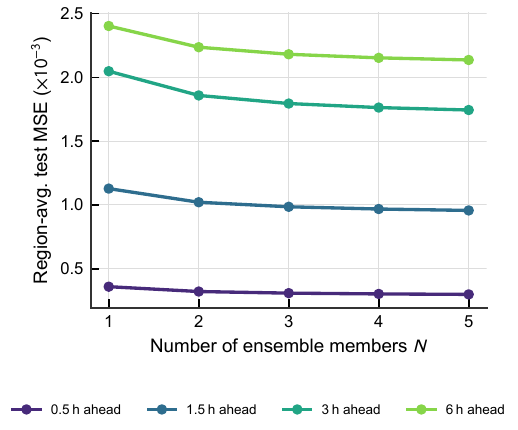}
\caption{Ensemble-size ablation for DE-Rec.MTR. Each point is the region-averaged test MSE of the deep ensemble as a function of the number of members $N$, averaged over all member subsets of that size; $N = 1$ is the mean single member and $N = 5$ is the full ensemble. Most of the gain is realised by two or three members, after which the curve flattens.}
\label{fig:ens_abl}
\end{figure}

\textbf{Ensemble size.}  DE-Rec.MTR averages $N = 5$ members, so it is fair to ask how much of its advantage survives with fewer. For each ensemble size $N$ from one to five, we average the test MSE over all subsets of that size so the result does not depend on which member is added first. Fig.~\ref{fig:ens_abl} plots the region-averaged error against $N$ for the four horizons. The curves fall steeply from one to two members and then flatten, with most of the gain realised by three members: going from one model to five reduces the error by about 17\% at 0.5~h, 15\% at 1.5~h and 3~h, and 11\% at 6~h, of which roughly two thirds is obtained at $N = 3$. A smaller ensemble of two or three members therefore captures most of the benefit when the training budget is limited, while the full five-member ensemble is a reasonable default when accuracy matters most.

Appendix~\ref{app:forecasts} shows the visualisation of the forecasts of all methods against the ground truth for each region and horizon, confirming that DE-Rec.MTR tracks the daily demand cycle most closely.

\subsection{Component and depth ablation}
\label{sec:ablation}

\begin{figure}[t]
\centering
\includegraphics[width=\linewidth]{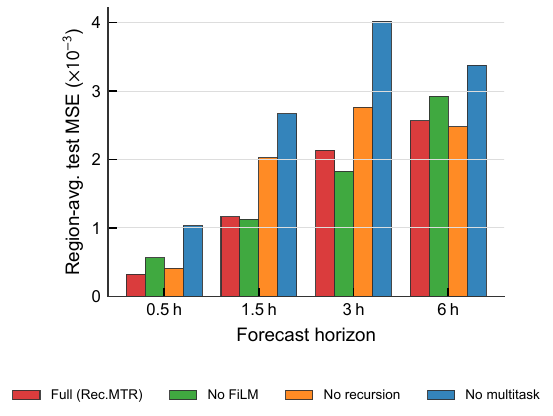}
\caption{Component ablation of Rec.MTR at fixed recursion depth $N_r = 2$. The per-region FiLM conditioning, the recursion (set to $N_r = 0$), or the multitask training (the per-region single-task model). Removing multitask training is the most damaging change at every horizon.}
\label{fig:comp_abl}
\end{figure}

To quantify the contribution of each component, we remove them one at a time and retrain from scratch at fixed recursion depth $N_r = 2$. We ablate the per-region FiLM conditioning (the shared state enters the block unmodulated), the recursion ($N_r = 0$, so the encoder output passes straight to the prediction heads), and multitask training (recovering the per-region single-task recursive model). Fig.~\ref{fig:comp_abl} reports the region-averaged test MSE of the full model and each ablated variant.

Multitask training contributes the largest gain. Removing it roughly triples the error at 0.5~h and still adds about a third at 6~h. Recursion is next: removing it hurts markedly at short and intermediate horizons (e.g., the 1.5~h error rises from $1.16$ to $2.02\times10^{-3}$) but has little effect at 6~h, consistent with our earlier finding that a single recursion step suffices at the longest horizon. FiLM conditioning helps most at the shortest and longest horizons and less in between, making it the least critical of the three. The ablation shows that sharing across regions drives most of the accuracy gain. Recursive refinement adds a further improvement, and per-region conditioning helps at the shortest and longest horizons.

\begin{figure*}[!ht]
\centering
\includegraphics[width=\linewidth]{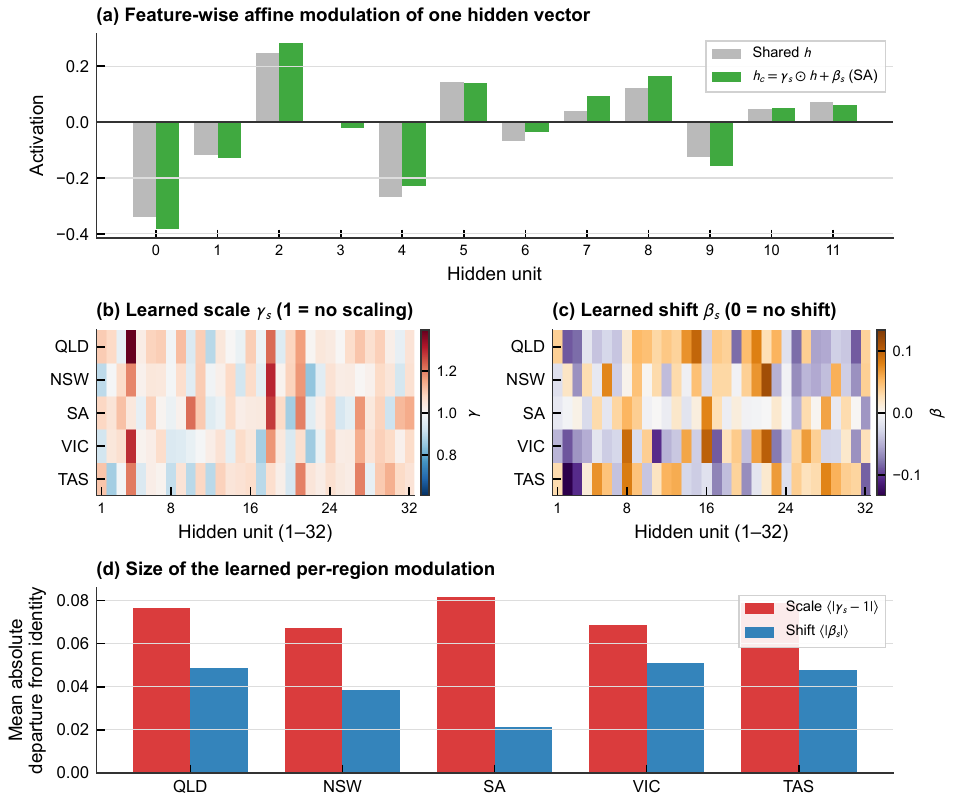}
\caption{What the per-region FiLM conditioning learns in Recursive MTL (trained at $N_r = 2$, 0.5~h horizon). (a) The affine map $h_c = \gamma_s \odot h + \beta_s$ applied to one shared hidden vector, scaling and shifting each unit for one region. (b) The learned scale $\gamma_s$ and (c) the learned shift $\beta_s$ for the five regions across the 32 hidden units, diverging around the identity values of one and zero. (d) The mean absolute departure of each region's $\gamma_s$ and $\beta_s$ from the identity, showing how much the shared computation is reshaped per region.}
\label{fig:film}
\end{figure*}

\textbf{Learned FiLM conditioning.}  To see what the conditioning actually learns, we recover the trained FiLM parameters and plot them in Figure~\ref{fig:film}. The layer applies a feature-wise affine map $h_c = \gamma_s \odot h + \beta_s$ to the shared latent state before the block, scaling each of the $d = 32$ hidden units by $\gamma_s$ and shifting it by $\beta_s$, as illustrated for one region in panel (a). Because $\gamma_s$ starts at one and $\beta_s$ at zero, any departure from that identity is specialisation the model has chosen to add. The learned values do depart from it, but modestly: the scales stay within roughly $\pm20\%$ of one and the shifts within about $\pm0.1$, and a few hidden units are consistently amplified across all regions while the per-region patterns differ elsewhere. The size of the modulation also varies by region, with Tasmania and New South Wales moving furthest from the identity and Victoria the least. This is consistent with the ablation: the conditioning gives each region a small, cheap adjustment of the shared representation rather than a wholesale change, which is why it helps yet is the least critical of the three components.

\begin{figure*}[t]
\centering
\includegraphics[width=\linewidth]{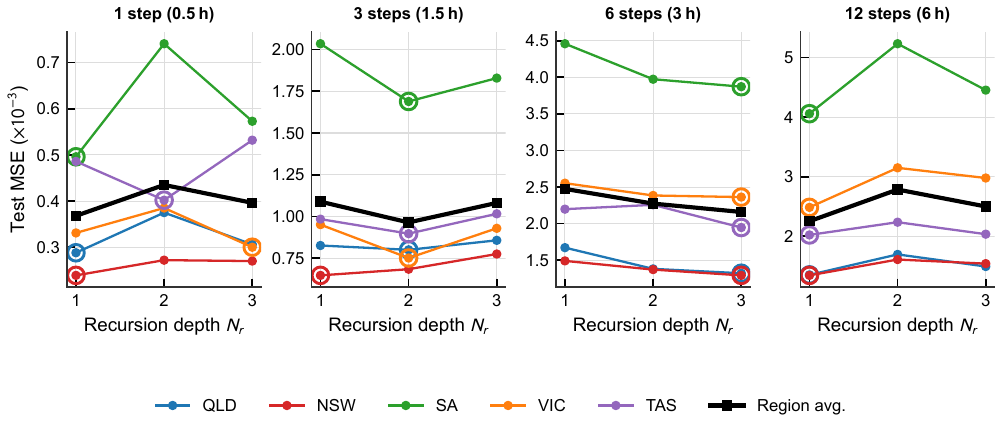}
\caption{Effect of the recursion depth $N_r$ on the test MSE of the Rec.MTR network, with one panel per horizon, a coloured line per region, and the region average in black. Open circles mark each region's best depth, which is the depth selected in the main results. One or two recursions are enough at every horizon; a third rarely helps.}
\label{fig:depth}
\end{figure*}

\textbf{Effect of recursion depth.}  Because depth in our model is set by the number of recursion steps $N_r$ rather than by the number of parameters, we can vary it freely. We find that the optimal depth depends on the horizon. A single recursion step ($N_r = 1$) is usually enough at the shortest horizon(0.5\,h). Two or three steps help at intermediate horizons (1.5\,h, 3\,h), where propagating the daily structure through additional refinement pays off. By 6\,h, $N_r = 1$ is again preferred. A short-horizon forecast is close to a smooth extrapolation of the recent state and needs little refinement. Mid-horizon forecasts benefit from a few refinement steps. At the longest horizon the signal is noisy enough that extra recursion mostly fits noise. Keeping $N_r$ small means the model stays compact even when it is most accurate. Fig.~\ref{fig:depth} shows the test error of the Rec.MTR network against the recursion depth for each region and horizon: the region-averaged error is flat or gently U-shaped, one or two recursions are enough in almost every case, and a third step rarely helps and sometimes hurts.

\subsection{Negative transfer analysis}
\label{sec:transfer}\label{sec:baselines}

A common concern with multitask learning is negative transfer: joint training may improve the average across tasks while hurting one or more individual tasks. Because the results in Table~\ref{tab:summary} are region averages, they can mask per-region degradation. To test for this we compute a per-region transfer metric $\Delta_s^h$ for each region $s$ and horizon $h$:
\begin{equation}
\label{eq:transfer}
\Delta_s^h \;=\; \frac{\mathrm{MSE}_{\mathrm{STL}}^{s,h} \;-\; \mathrm{MSE}_{\mathrm{MTL}}^{s,h}}{\mathrm{MSE}_{\mathrm{STL}}^{s,h}} \;\times\; 100\%.
\end{equation}
A positive value means multitask training reduces the error for that region (positive transfer); a negative value means it increases the error (negative transfer). We evaluate this metric for all six STL-to-MTL comparisons in our experiments: the four standard backbones (RNN, LSTM, GRU, CNN-LSTM) from Table~\ref{tab:summary} and the two configurations of the proposed recursive methods (Rec.MTR and DE-Rec.MTR) compared against Recursive SL.

\begin{figure*}[t]
\centering
\includegraphics[width=\linewidth]{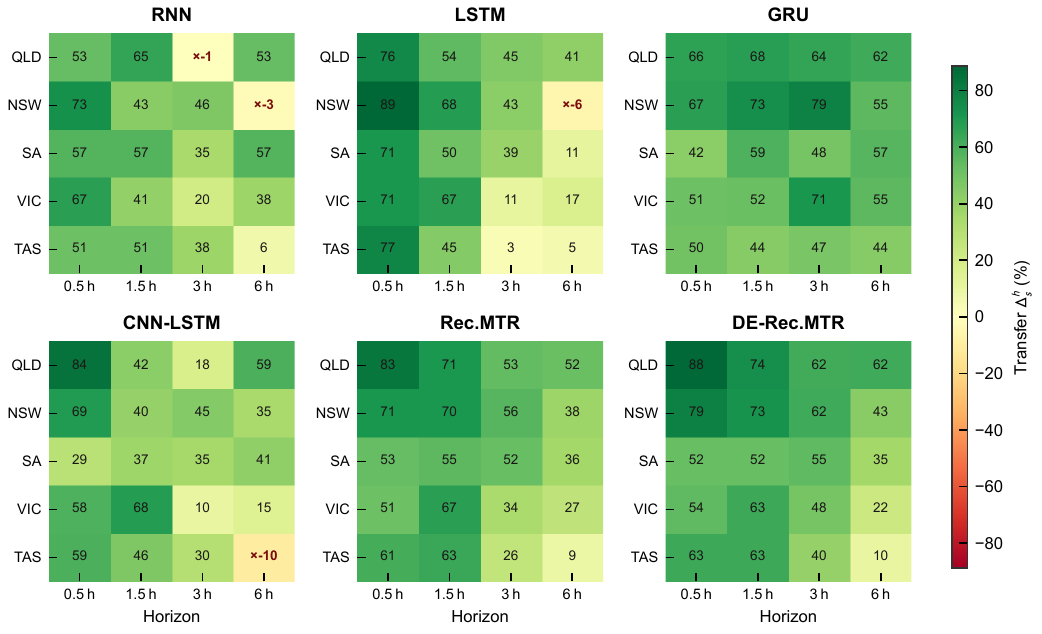}
\caption{Per-region transfer metric $\Delta_s^h$ (Eq.~\ref{eq:transfer}) for six STL-to-MTL comparisons. Green cells indicate positive transfer (MTL reduces error); red cells marked with $\times$ indicate negative transfer (MTL increases error). Only 4 of 120 cells show negative transfer, all in the standard backbones and all small in magnitude. The recursive methods (bottom centre and bottom right) show strictly positive transfer in all twenty region-horizon cells.}
\label{fig:transfer}
\end{figure*}

Fig.~\ref{fig:transfer} shows the result as a set of heatmaps, one per method, with all twenty region-horizon cells annotated. Across the 120 cells in the figure, only four show negative transfer (marked with $\times$), all in the standard backbones and all at the longer horizons: RNN in QLD at 3~h ($-0.7\%$), RNN in NSW at 6~h ($-2.6\%$), LSTM in NSW at 6~h ($-5.5\%$), and CNN-LSTM in TAS at 6~h ($-9.8\%$). The GRU backbone has no negative cells at all. These four cases are small in magnitude and fall within the seed-to-seed variance, so they represent marginal fluctuations rather than systematic harm.

The recursive methods show strictly positive transfer in all twenty cells. The weakest cell for DE-Rec.MTR is TAS at 6~h, where the MSE still drops by 10\%. No region is hurt at any horizon. This result is consistent with the component ablation in Section~\ref{sec:ablation}. It also supports the claim that per-region FiLM conditioning prevents the gradient conflicts that cause negative transfer in hard-sharing architectures. The conditioning layers let the shared encoder learn features common to all regions while the region-specific affine transform adapts those features to each region's demand level and shape.

\subsection{Alternative ensemble strategies}
\label{sec:ensemble}

Many operational uses of a demand forecast need more than a point estimate. Reserve sizing and risk-aware dispatch depend on how confident the forecast is. We therefore compare how the recursive multitask model behaves when turned into a probabilistic forecaster, and which form of ensembling gives the best accuracy. We compare three ways of building an ensemble of the model that each also yield a predictive distribution. Monte Carlo dropout (MC dropout) keeps dropout active at test time and averages several stochastic forward passes~\cite{gal2016dropout}. BatchEnsemble trains several members that share the bulk of their weights and differ only through cheap rank-one factors, keeping memory and training cost close to a single model~\cite{wen2020batchensemble}. We also test a combined variant that draws stochastic forward passes from each BatchEnsemble member. All three use the recursive multitask backbone unchanged and are evaluated under the same protocol as the rest of the paper, with the mean of the ensemble as the forecast and its standard deviation as the predictive uncertainty.

\begin{table*}[t]
\centering
\caption{Ensemble comparison for the recursive multitask model. Three stochastic-ensemble variants. Metrics averaged over the five regions, reported as mean $\pm$ standard deviation over three random seeds (42, 43, 44).}
\label{tab:ensemble}
\small\setlength{\tabcolsep}{4pt}
\resizebox{\textwidth}{!}{%
\begin{tabular}{llccccc}
\toprule
Horizon & Method & MAE & MSE ($\times10^{-3}$) & RMSE & $R^2$ & pred.\ std \\
\midrule
\multirow{3}{*}{0.5 h}
  & BatchEnsemble & $\mathbf{0.0142} \pm 0.0003$ & $\mathbf{0.36} \pm 0.01$ & $\mathbf{0.0187} \pm 0.0004$ & $\mathbf{0.970} \pm 0.001$ & $0.0045 \pm 0.0009$ \\
  & MC dropout    & $0.0173 \pm 0.0004$ & $0.52 \pm 0.02$ & $0.0226 \pm 0.0005$ & $0.956 \pm 0.002$ & $0.0291 \pm 0.0004$ \\
  & Combined      & $0.0178 \pm 0.0004$ & $0.57 \pm 0.03$ & $0.0235 \pm 0.0007$ & $0.952 \pm 0.003$ & $0.0327 \pm 0.0002$ \\
\midrule
\multirow{3}{*}{1.5 h}
  & BatchEnsemble & $\mathbf{0.0252} \pm 0.0008$ & $\mathbf{1.14} \pm 0.07$ & $\mathbf{0.0332} \pm 0.0011$ & $\mathbf{0.907} \pm 0.006$ & $0.0122 \pm 0.0016$ \\
  & MC dropout    & $0.0269 \pm 0.0005$ & $1.25 \pm 0.02$ & $0.0349 \pm 0.0004$ & $0.896 \pm 0.002$ & $0.0342 \pm 0.0003$ \\
  & Combined      & $0.0294 \pm 0.0007$ & $1.53 \pm 0.09$ & $0.0386 \pm 0.0011$ & $0.874 \pm 0.007$ & $0.0385 \pm 0.0003$ \\
\midrule
\multirow{3}{*}{3 h}
  & BatchEnsemble & $0.0378 \pm 0.0018$ & $2.76 \pm 0.25$ & $0.0511 \pm 0.0024$ & $0.780 \pm 0.019$ & $0.0165 \pm 0.0013$ \\
  & MC dropout    & $\mathbf{0.0369} \pm 0.0004$ & $\mathbf{2.48} \pm 0.04$ & $\mathbf{0.0490} \pm 0.0004$ & $\mathbf{0.797} \pm 0.004$ & $0.0339 \pm 0.0006$ \\
  & Combined      & $0.0439 \pm 0.0010$ & $3.55 \pm 0.17$ & $0.0586 \pm 0.0013$ & $0.712 \pm 0.013$ & $0.0399 \pm 0.0008$ \\
\midrule
\multirow{3}{*}{6 h}
  & BatchEnsemble & $\mathbf{0.0355} \pm 0.0005$ & $\mathbf{2.49} \pm 0.07$ & $\mathbf{0.0484} \pm 0.0008$ & $\mathbf{0.802} \pm 0.006$ & $0.0112 \pm 0.0010$ \\
  & MC dropout    & $0.0399 \pm 0.0008$ & $2.98 \pm 0.08$ & $0.0533 \pm 0.0009$ & $0.760 \pm 0.008$ & $0.0307 \pm 0.0003$ \\
  & Combined      & $0.0423 \pm 0.0005$ & $3.25 \pm 0.07$ & $0.0560 \pm 0.0006$ & $0.736 \pm 0.005$ & $0.0366 \pm 0.0008$ \\
\bottomrule
\end{tabular}}
\end{table*}

Table~\ref{tab:ensemble} reports the region-averaged accuracy of the three variants together with the mean predictive spread they produce. BatchEnsemble is the most accurate of the three at three of the four horizons, giving the lowest MAE, MSE, and RMSE and the highest $R^2$ at 0.5~h, 1.5~h, and 6~h ahead, while MC dropout is marginally ahead at 3~h (MSE $2.48$ against $2.76\times10^{-3}$). Combining the two is consistently the least accurate, which indicates that adding dropout noise on top of the rank-one members costs more in bias than it returns in diversity. The ordering on predictive spread is the reverse: MC dropout and the combined variant report a much larger standard deviation (around $0.03$ to $0.04$) than BatchEnsemble (below $0.017$ at every horizon), because sampling the dropout mask injects more variability than the low-rank perturbations alone. As with the point forecasts, accuracy degrades with the horizon for all three, with $R^2$ falling from about $0.97$ at 0.5~h to between $0.71$ and $0.80$ at the two longest horizons.

Compared with the deterministic results, none of these variants matches DE-Rec.MTR, whose region-averaged MSE of $0.29$, $0.90$, $1.88$, and $2.22\times10^{-3}$ is below every entry in Table~\ref{tab:ensemble}. BatchEnsemble comes closest and is on par with a single Rec.MTR model at the shortest horizon ($0.36$ against $0.34\times10^{-3}$, within the run-to-run spread), but it falls behind as the horizon grows. This is the expected trade-off: the deep ensemble trains five fully independent models and so removes the most variance, whereas BatchEnsemble and MC dropout obtain calibrated uncertainty at roughly the cost of a single model but with less diverse members. For a probabilistic forecast at low overhead, BatchEnsemble is the most accurate of the three. When point accuracy is the only concern, the deep ensemble remains the better choice.

\section{Conclusions and future work}
\label{sec:conc}

We presented the Recursive Multitask Network
(Rec.MTR) for multi-region short-horizon regional electricity forecasting, parameterised by the ensemble size $N$ and built on weight-tied recursion
blocks without mixture-of-experts routing. The Recursive Multitask Network (Rec.MTR) builds on a shared LSTM encoder and a weight-tied recursion block, which captures demand dynamics across all regions, with region-specific FiLM conditioning and prediction heads. The Deep Ensemble of Recursive Multitask Networks (DE-Rec.MTR) builds on Rec.MTR by training five independent models ($N=5$) and averaging their forecasts to gain additional accuracy and to provide a measure of uncertainty. The Rec.MTR network, on average, improved test error of the per-region single-task baseline by 52\% for five NEM regions of Australia over three months of half-hourly data. It was also the best method at predicting electricity demand 1.5~h in advance. DE-Rec.MTR further extended this to best results for all four horizons, and for sixteen of the twenty region-horizon configurations. Averaging the five models of DE-Rec.MTR resulted in a further 6\% improvement compared to Rec.MTR. Both architectures stayed compact by employing weight reuse instead of increasing the number of parameters. The Rec.MTR had about 17,500 parameters and the DE-Rec.MTR had about 87,500, which is comparable to five individual single-region models. Two future directions can be investigated. First, the evaluation can be extended to more regions (states), longer time series, and additional input features, including calendar variables, weather forecasts, and other conditions, would test the generalization of the multitask gains. Second, extending the use of the shared recursive backbone with FiLM conditioning to other forecasting problems, such as multi-building or multi-feeder load forecasting, would test the flexibility of the approach beyond regional energy demand.

\section*{Acknowledgments}

\section*{Source code}
The source code of the paper will be available on GitHub upon acceptance.
\appendix
\setcounter{figure}{0}
\renewcommand{\thefigure}{A.\arabic{figure}}
\setcounter{table}{0}
\renewcommand{\thetable}{A.\arabic{table}}
\section{Forecast visualizations}
\label{app:forecasts}

\begin{figure*}[t]
\centering
\includegraphics[width=\linewidth]{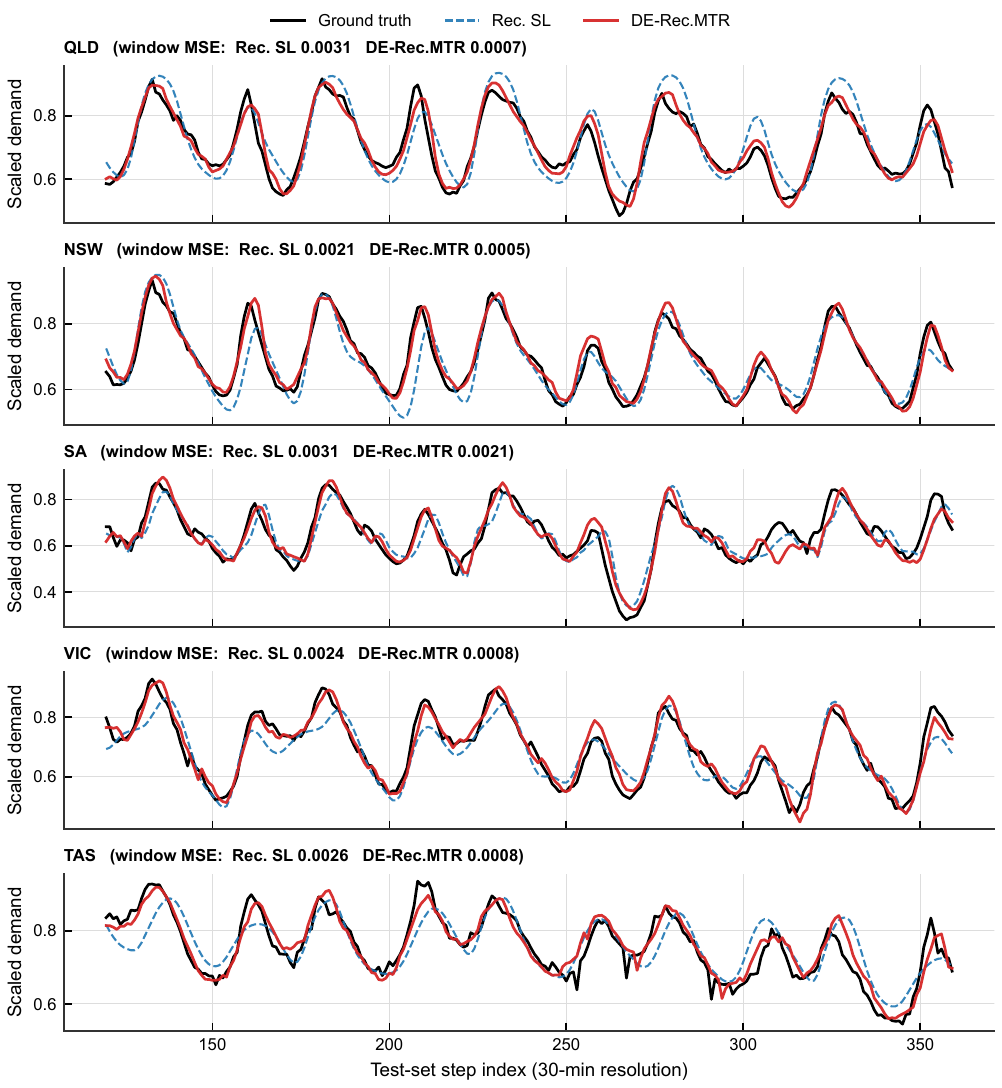}
\caption{Forecasts on the test set at 3 steps ahead (1.5~h) for the five regions. The DE-Rec.MTR ensemble (solid) follows the ground truth (dark) more closely than the single-task recursive model (dashed), which tends to lag the peaks.}
\label{fig:pred}
\end{figure*}

To complement the aggregate errors in Section~\ref{sec:exp}, we plot the test-set forecasts of every method against the ground truth for each region and horizon. Fig.~\ref{fig:pred} overlays the ground truth with the single-task and DE-Rec.MTR forecasts on a segment of the test set at 1.5~h ahead. The DE-Rec.MTR forecasts track both the timing and the amplitude of the demand peaks closely in every region, while the single-task forecasts tend to lag the peaks and overshoot the troughs. The gap is visible across all five regions and is consistent with the error reductions in Tables~\ref{tab:summary} and \ref{tab:full}.

\begin{figure*}[t]
\centering
\includegraphics[width=\linewidth]{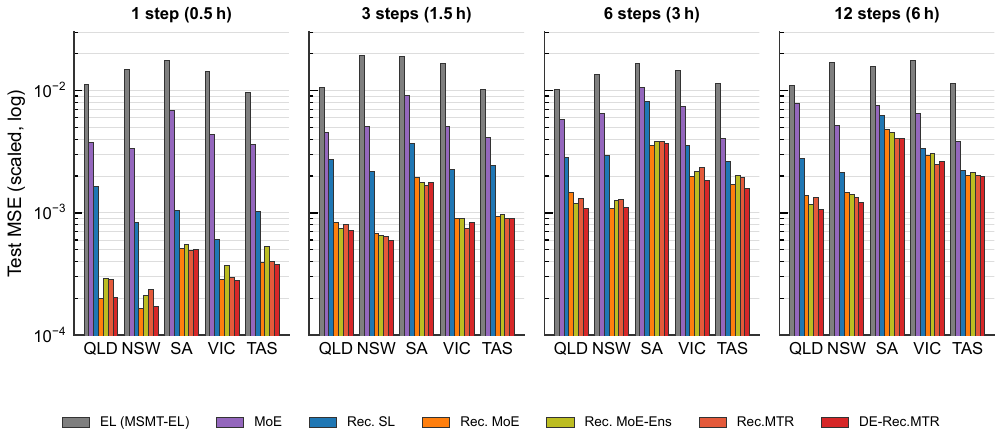}
\caption{Test MSE by region and horizon on a logarithmic scale for all seven methods. The four recursive multitask methods are the lowest bars in every group and cluster tightly, with DE-Rec.MTR (Rec.MTR-Ens) usually the lowest.}
\label{fig:comp}
\end{figure*}

Fig.~\ref{fig:comp} summarises the comparison across all methods, regions, and horizons on a logarithmic scale. The ordering is stable: the four recursive multitask methods have the lowest error in every group and cluster tightly together, with DE-Rec.MTR usually the lowest, followed by the single-task recursive model, then the MoE baseline, and finally the ensemble learning baseline.

\begin{figure*}[p]
\centering
\includegraphics[width=\linewidth]{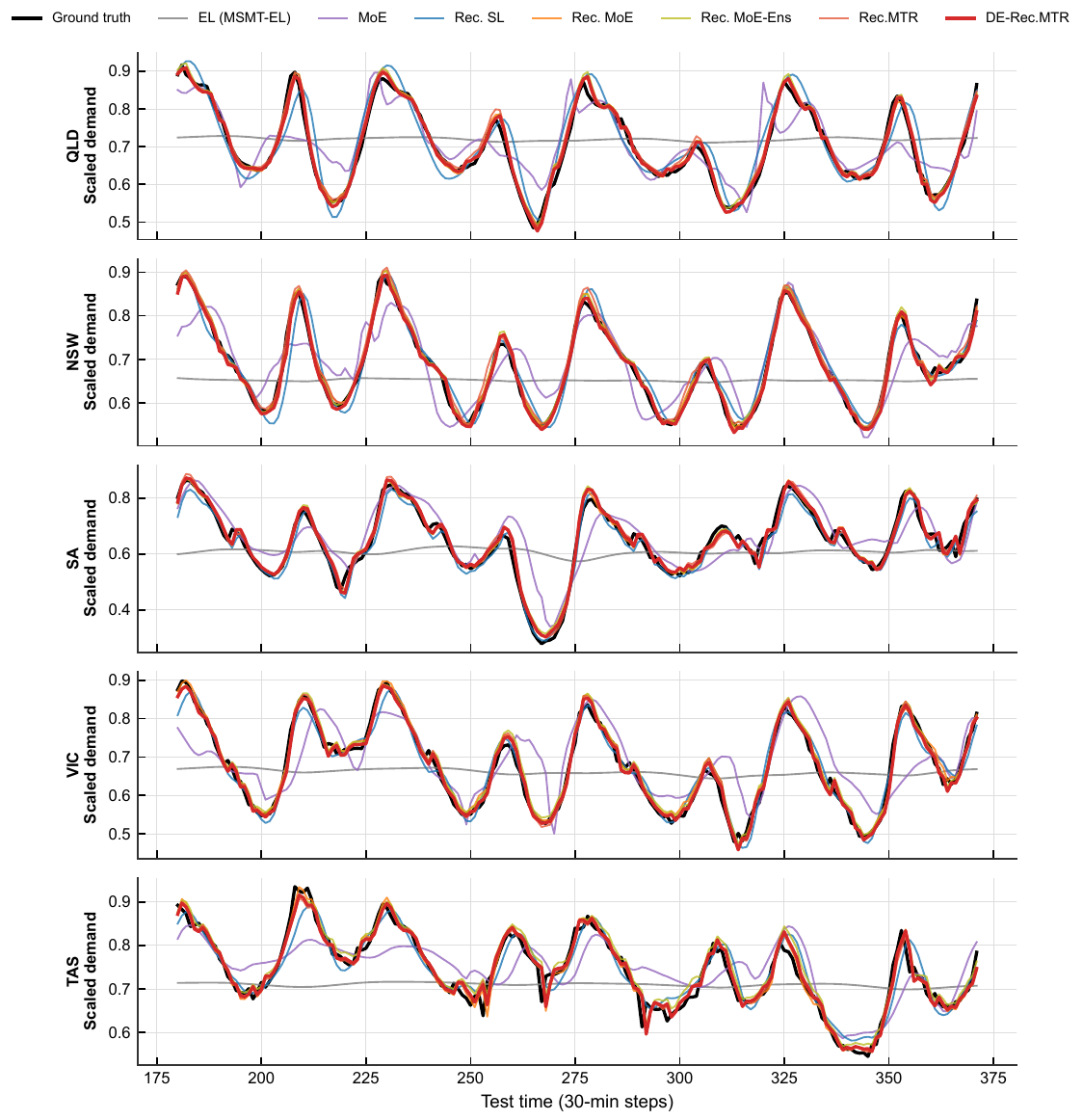}
\caption{Test-set forecasts for all methods, one step (0.5\,h) ahead, by region.}
\label{fig:fc1}
\end{figure*}

\begin{figure*}[p]
\centering
\includegraphics[width=\linewidth]{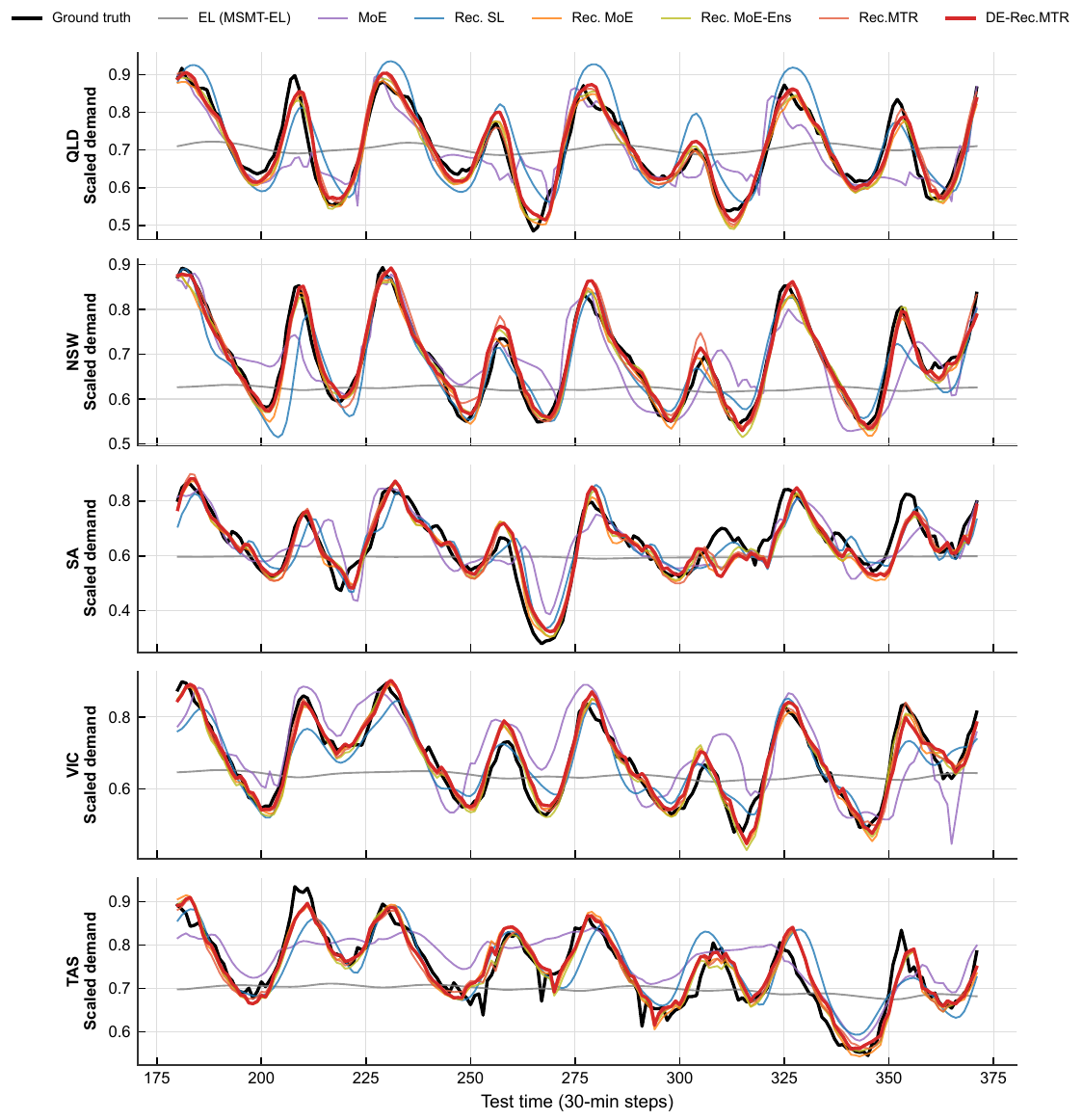}
\caption{Test-set forecasts for all methods, three steps (1.5\,h) ahead, by region.}
\label{fig:fc3}
\end{figure*}

\begin{figure*}[p]
\centering
\includegraphics[width=\linewidth]{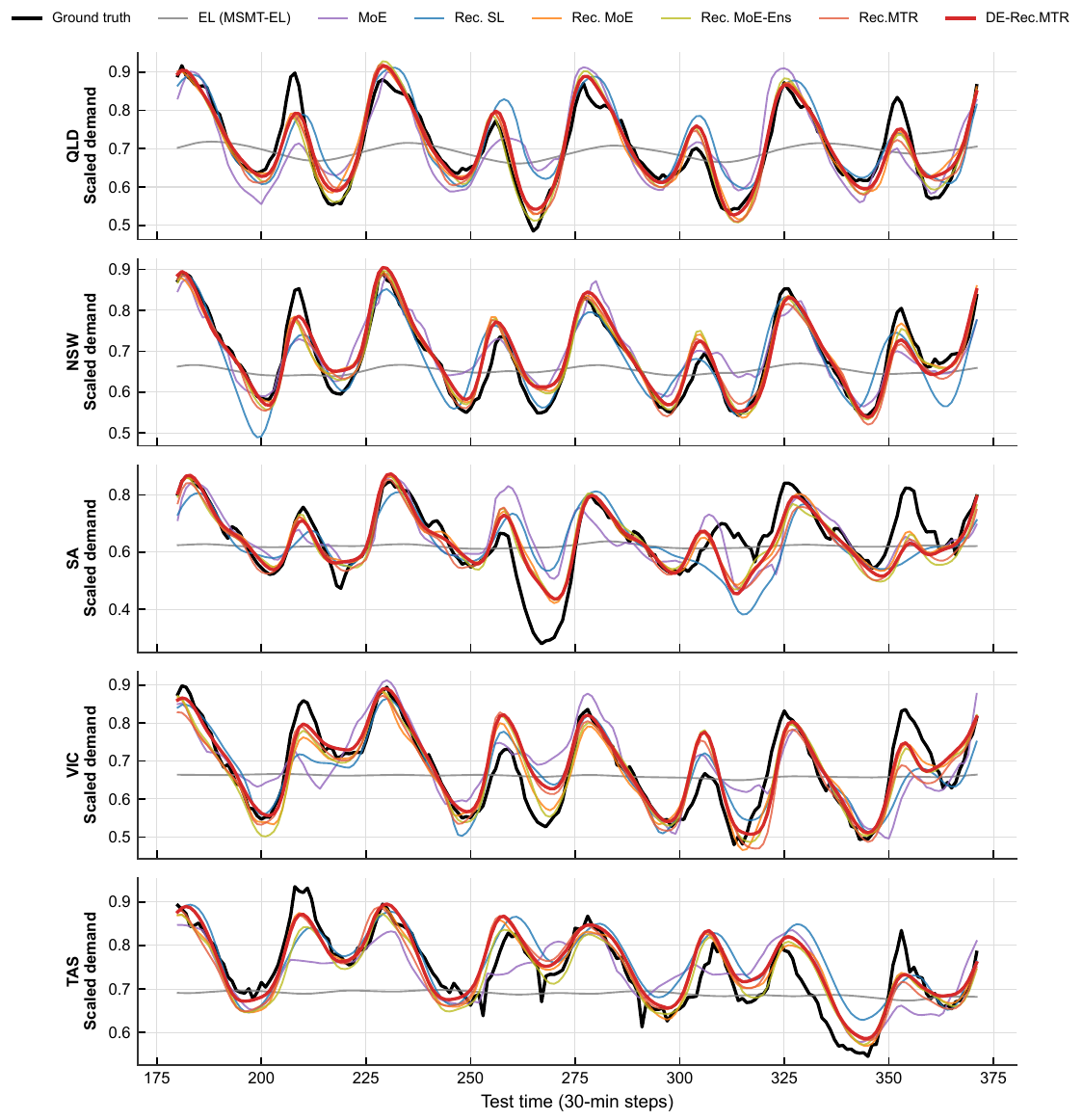}
\caption{Test-set forecasts for all methods, six steps (3\,h) ahead, by region.}
\label{fig:fc6}
\end{figure*}

\begin{figure*}[p]
\centering
\includegraphics[width=\linewidth]{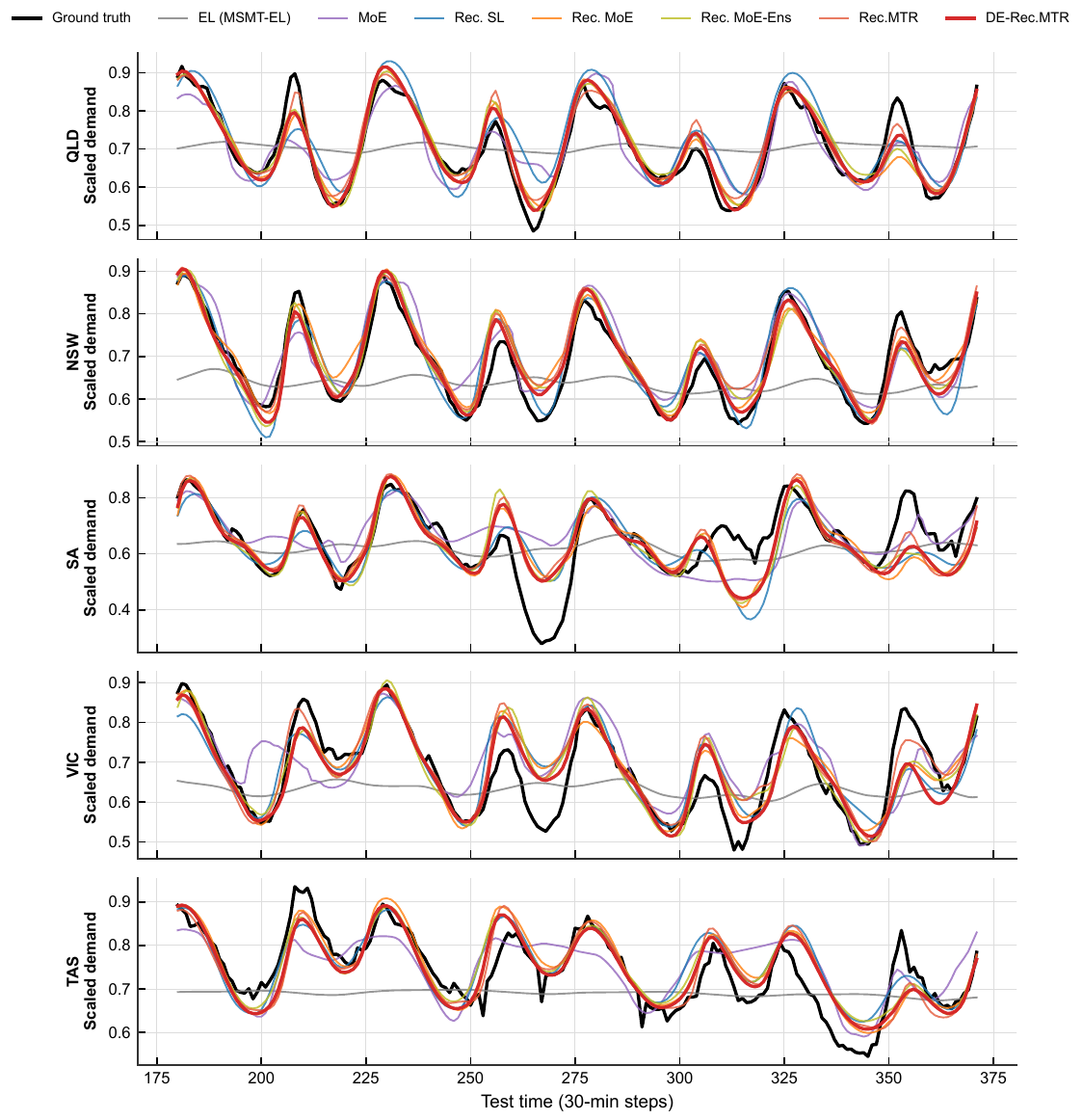}
\caption{Test-set forecasts for all methods, twelve steps (6\,h) ahead, by region.}
\label{fig:fc12}
\end{figure*}

Figures~\ref{fig:fc1} to \ref{fig:fc12} show a four-day window (192 half-hourly steps) of the 864-point test set, with one panel per region and all seven methods overlaid. The DE-Rec.MTR ensemble follows the daily demand cycle closely at all horizons and stays close to the ground truth even at six hours ahead. The MSMT-EL baseline (EL) predicts close to the regional mean and captures little of the intraday variation, while the jointly trained MoE model tracks the cycle but overshoots the daily peaks and troughs.

\section{Baseline forecast overlays}
\label{app:baselines}

\begin{figure}[p]
\centering
\includegraphics[width=\linewidth]{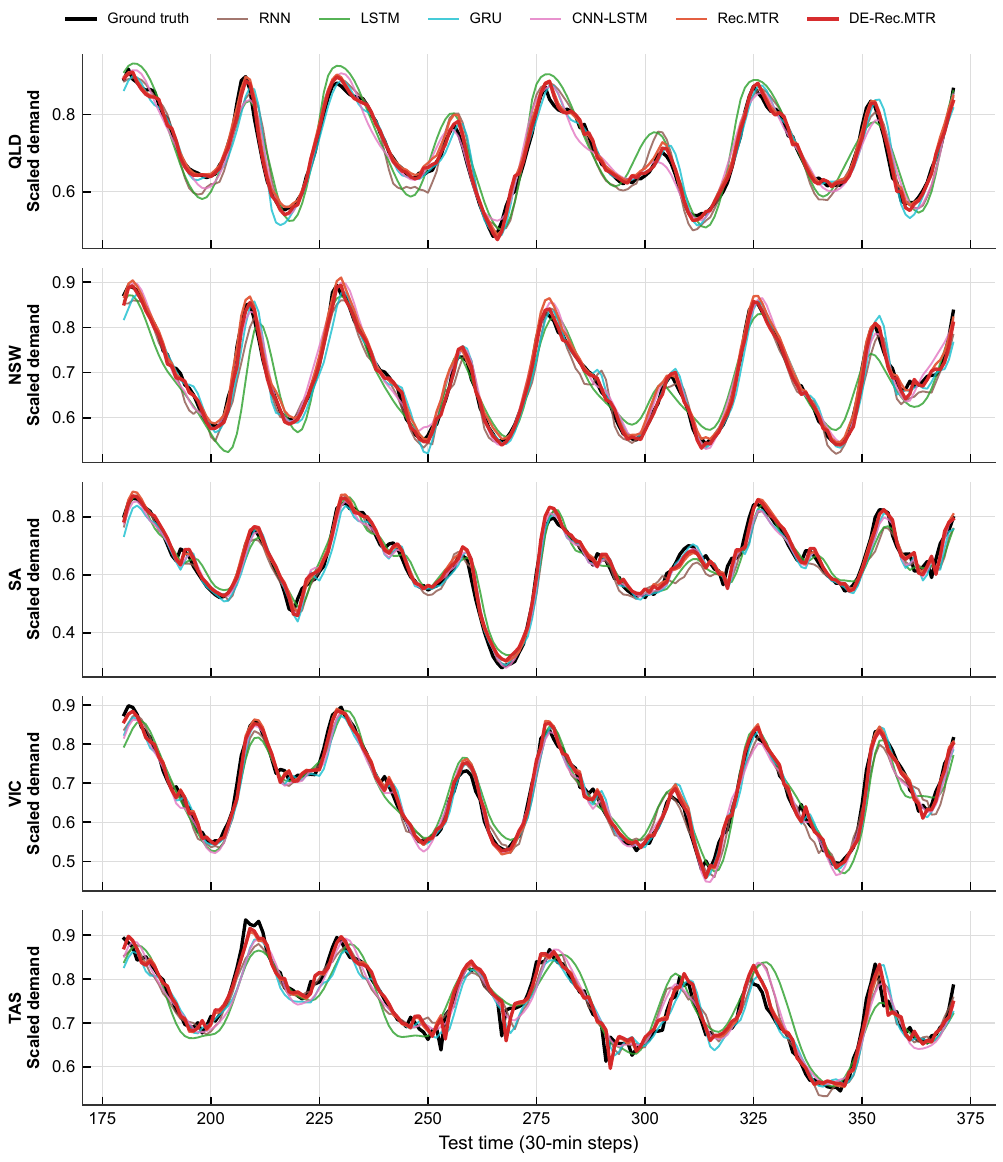}
\caption{Single-task baseline forecasts with the proposed recursive multitask models, one step (0.5\,h) ahead, by region.}
\label{fig:bstl1}
\end{figure}

\begin{figure}[p]
\centering
\includegraphics[width=\linewidth]{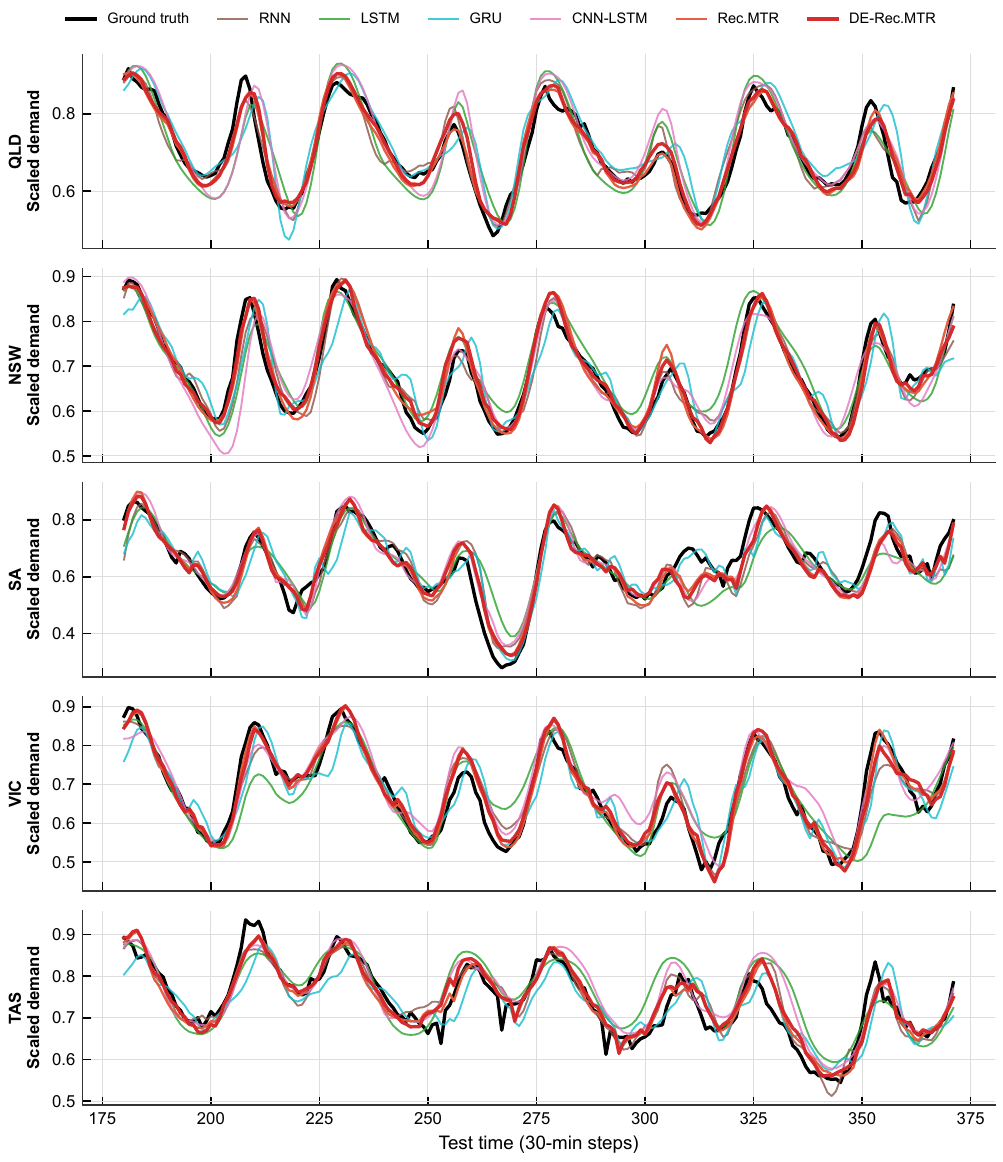}
\caption{Single-task baseline forecasts with the proposed recursive multitask models, three steps (1.5\,h) ahead, by region.}
\label{fig:bstl3}
\end{figure}

\begin{figure}[p]
\centering
\includegraphics[width=\linewidth]{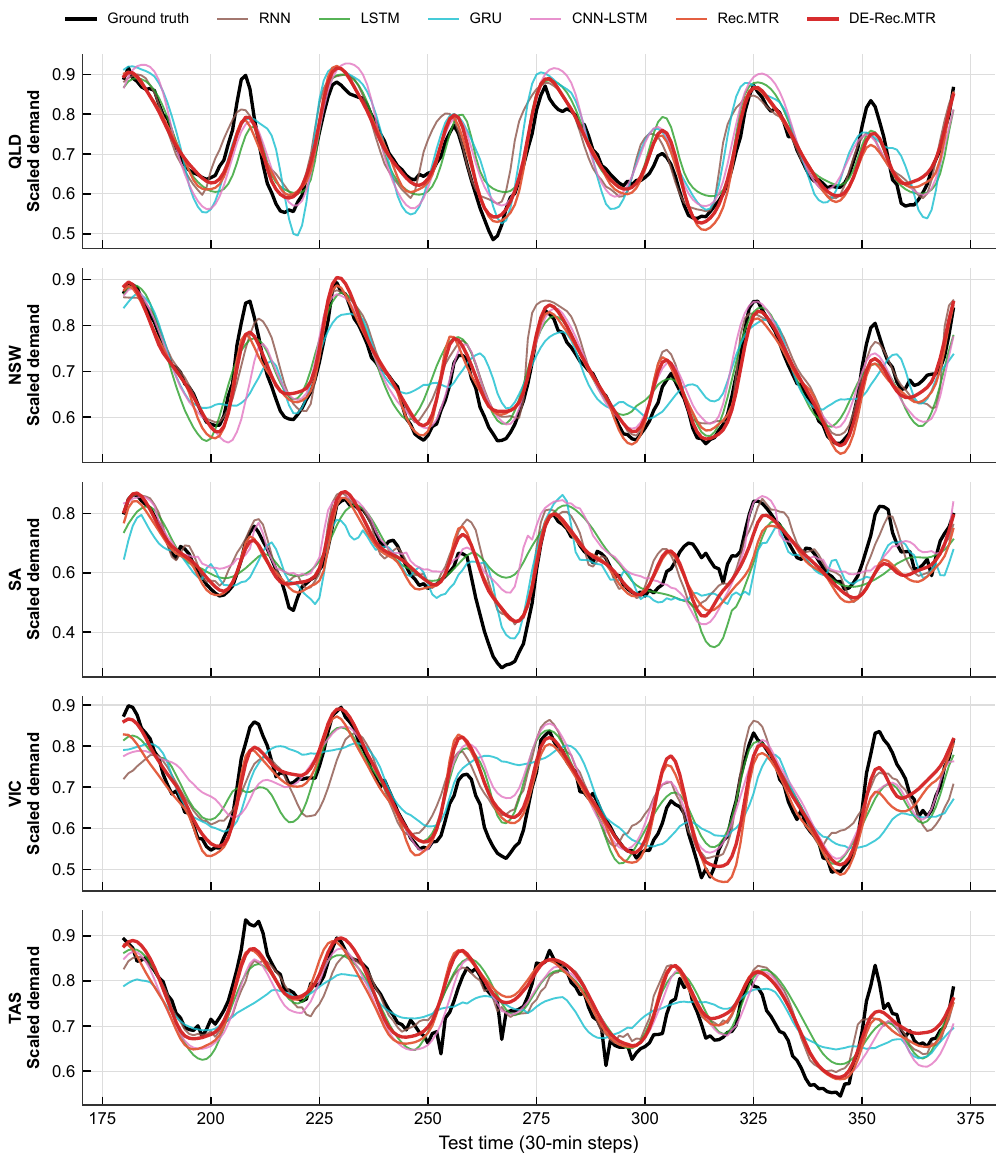}
\caption{Single-task baseline forecasts with the proposed recursive multitask models, six steps (3\,h) ahead, by region.}
\label{fig:bstl6}
\end{figure}

\begin{figure}[p]
\centering
\includegraphics[width=\linewidth]{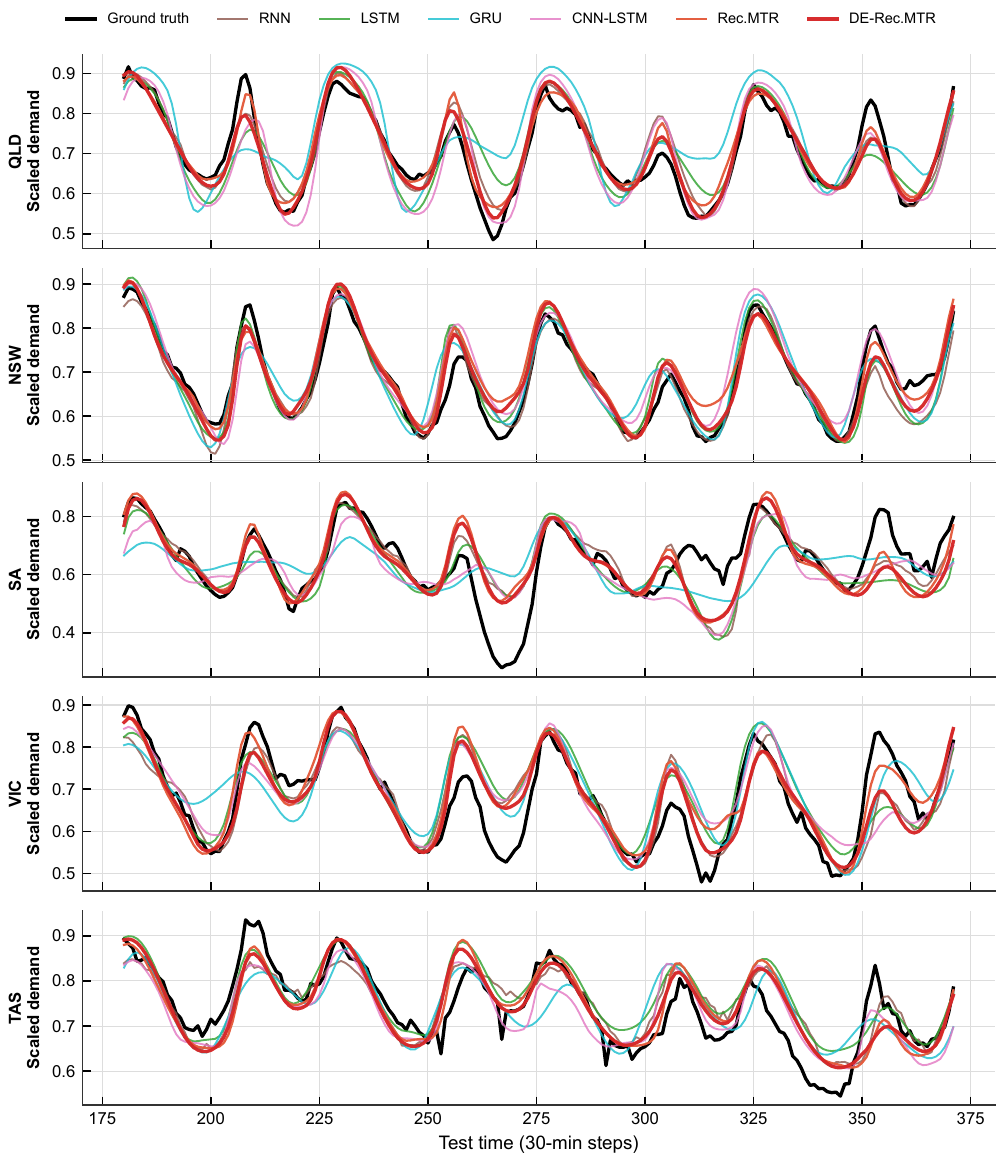}
\caption{Single-task baseline forecasts with the proposed recursive multitask models, twelve steps (6\,h) ahead, by region.}
\label{fig:bstl12}
\end{figure}

\begin{figure}[p]
\centering
\includegraphics[width=\linewidth]{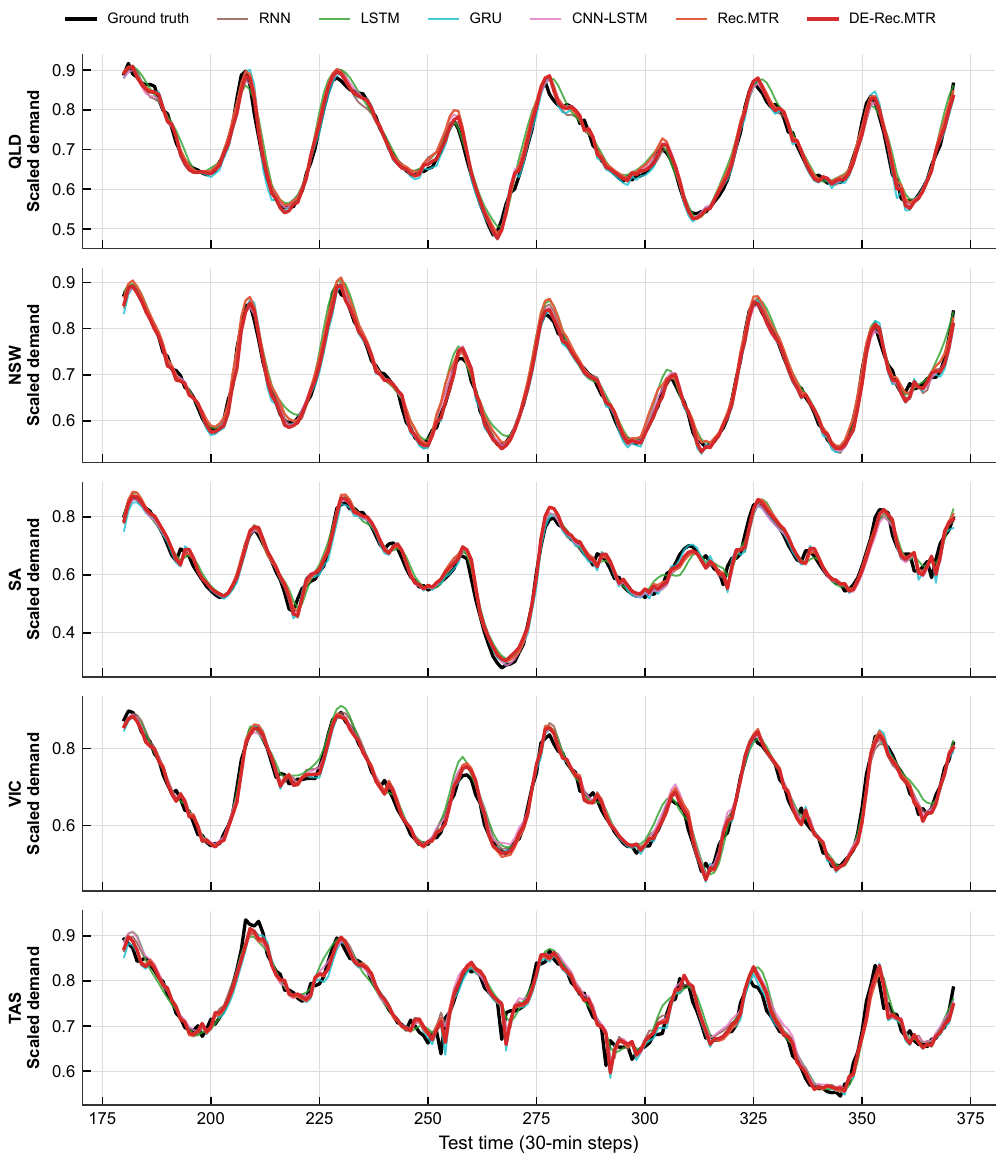}
\caption{Multitask baseline forecasts with the proposed recursive multitask models, one step (0.5\,h) ahead, by region.}
\label{fig:bmtl1}
\end{figure}

\begin{figure}[p]
\centering
\includegraphics[width=\linewidth]{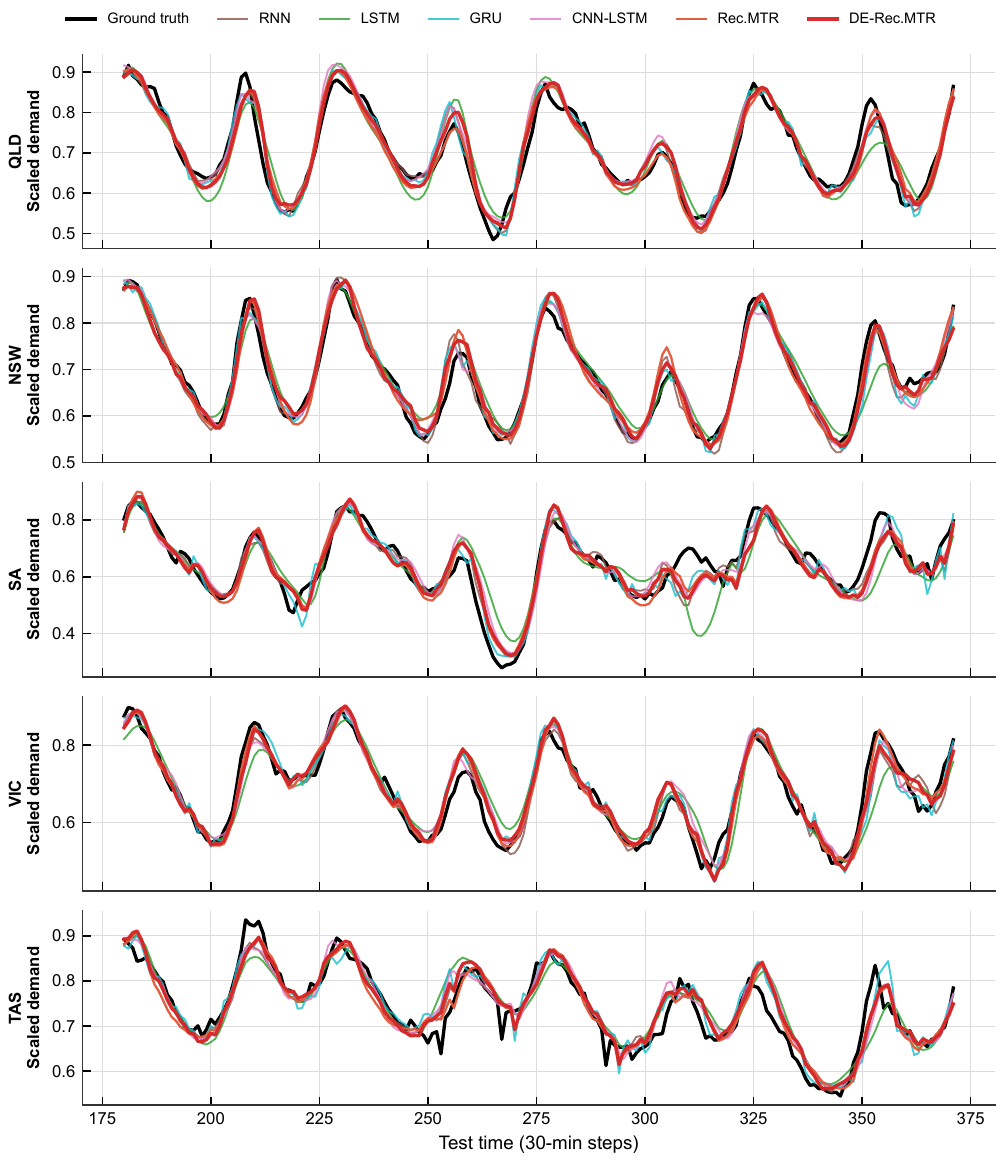}
\caption{Multitask baseline forecasts with the proposed recursive multitask models, three steps (1.5\,h) ahead, by region.}
\label{fig:bmtl3}
\end{figure}

\begin{figure}[p]
\centering
\includegraphics[width=\linewidth]{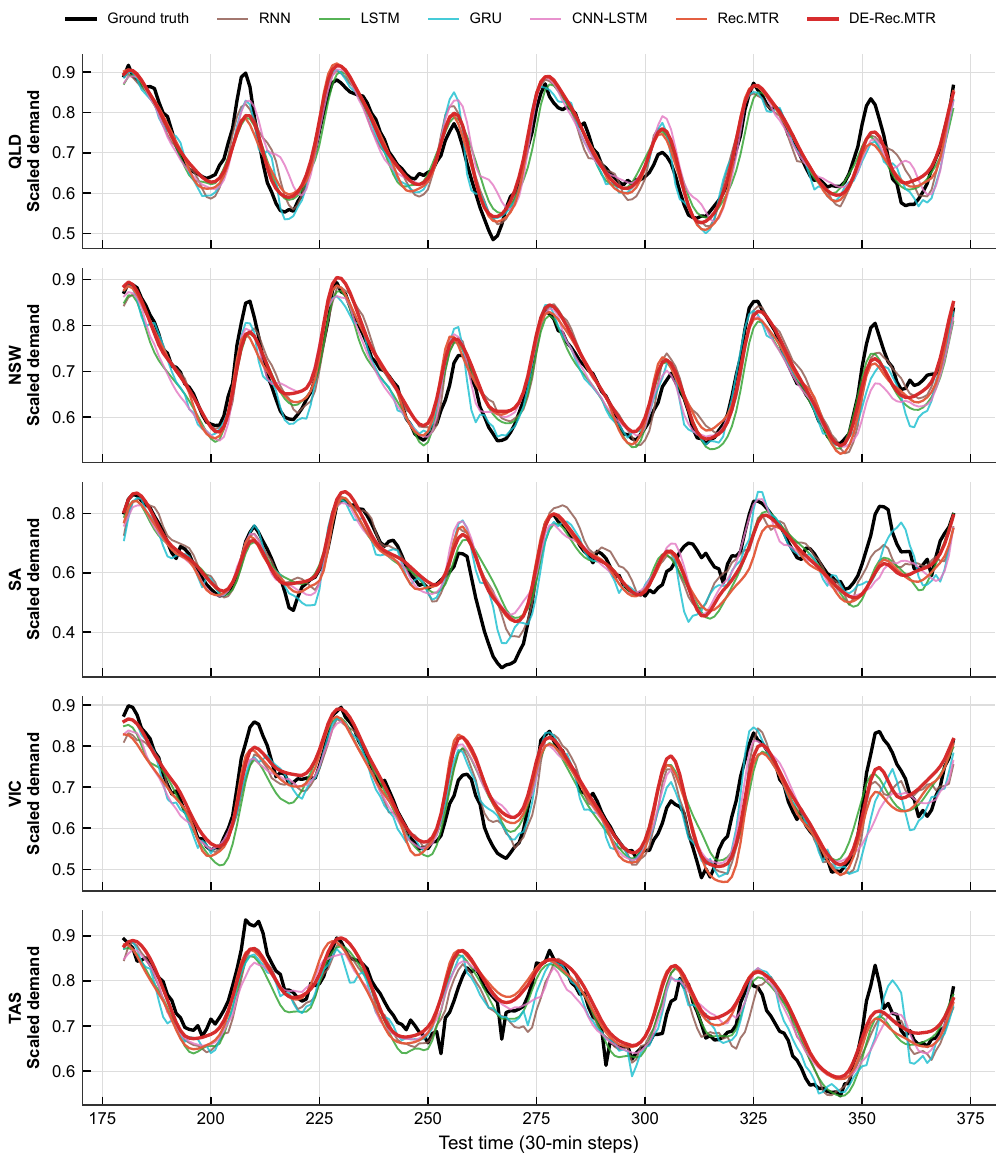}
\caption{Multitask baseline forecasts with the proposed recursive multitask models, six steps (3\,h) ahead, by region.}
\label{fig:bmtl6}
\end{figure}

\begin{figure}[p]
\centering
\includegraphics[width=\linewidth]{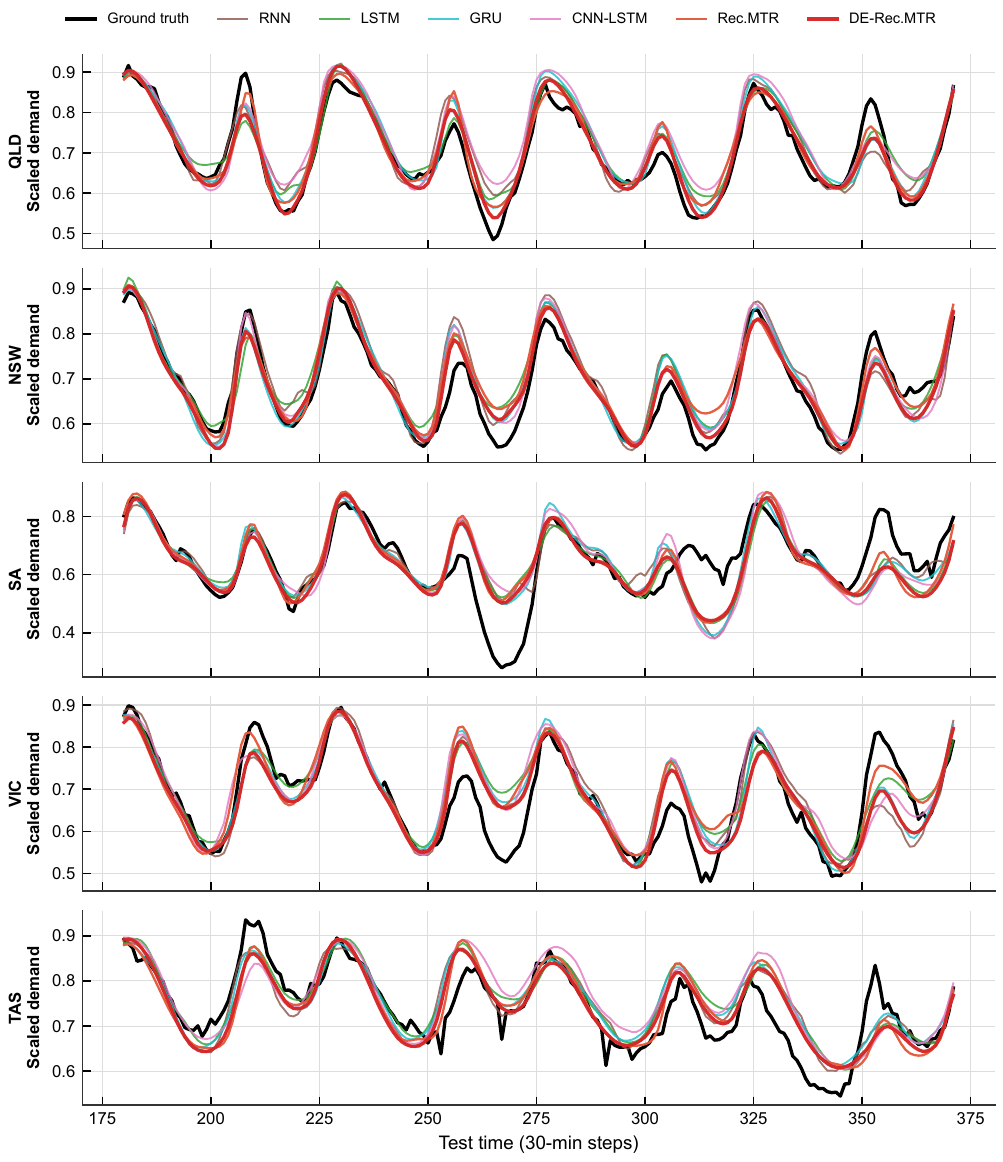}
\caption{Multitask baseline forecasts with the proposed recursive multitask models, twelve steps (6\,h) ahead, by region.}
\label{fig:bmtl12}
\end{figure}

To read the single-task and multitask baselines of Section~\ref{sec:main} against our proposed models, we plot their forecasts separately for the two training modes. Figures~\ref{fig:bstl1} to \ref{fig:bstl12} show the four single-task backbones (RNN, LSTM, GRU, and CNN-LSTM, each trained on one region only), and Figures~\ref{fig:bmtl1} to \ref{fig:bmtl12} show the same backbones trained jointly with a shared encoder and per-region heads. Our Rec.MTR model and DE-Rec.MTR appear in both sets as a common reference. Each figure covers a four-day window of the 864-point test set with one panel per region, in scaled units. The forecasts shown are from the seed-42 run. The single-task backbones drift and overshoot at the daily turning points, most visibly the single-task LSTM, whereas the same backbones trained jointly track the demand cycle more tightly, and the two recursive multitask models stay closest to the ground truth in both sets and at every horizon.

\bibliographystyle{elsarticle-num}
\bibliography{references}
\end{document}